\documentclass[11pt]{article}
\usepackage[preprint]{acl}
\usepackage{times}
\usepackage{latexsym}
\usepackage[T1]{fontenc}
\usepackage[utf8]{inputenc}
\usepackage{microtype}
\usepackage[noupquote]{inconsolata}
\usepackage{amsmath,amssymb}
\usepackage{booktabs}
\usepackage{graphicx}
\usepackage{xcolor}
\usepackage{placeins}
\usepackage{enumitem}
\usepackage{amsthm}
\newtheorem{proposition}{Proposition}

\makeatletter
\def\cref@app#1:#2\@nil{%
  \def\cref@pfx{#1}\def\cref@appkey{app}%
  \ifx\cref@pfx\cref@appkey\hyperref[#1:#2]{Appendix~\ref*{#1:#2}}\else\autoref{#1:#2}\fi
}
\DeclareRobustCommand{\cref}[1]{\cref@app#1\@nil}
\DeclareRobustCommand{\Cref}[1]{\cref@app#1\@nil}
\makeatother

\newcommand{\method}{MoRS}

\newcommand{\BoundPlain}{0.021}

\newcommand{\TabPostBody}{%
Base & no & 75.7 & 71.2 & 71.6 & 47.0 & 38.3 & 44.7 & 43.3 & 44.9 \\
Base & yes & 75.9 & 76.0 & 76.0 & 65.8 & 68.3 & 47.7 & 47.3 & 48.6 \\
CPT & no & 75.9 & 71.6 & 72.8 & 46.1 & 43.4 & 44.9 & 40.7 & 40.7 \\
CPT & yes & 75.4 & 75.7 & 75.3 & 66.4 & 67.8 & 47.1 & 46.8 & 46.4 \\
}
\newcommand{\TabPostNllBody}{%
Base & no & 0.152 & 0.175 & 0.161 & 0.599 & 0.614 & 0.602 \\
Base & yes & 0.153 & 0.152 & 0.152 & 0.600 & 0.600 & 0.599 \\
CPT & no & 0.152 & 0.172 & 0.160 & 0.603 & 0.616 & 0.605 \\
CPT & yes & 0.153 & 0.153 & 0.153 & 0.603 & 0.603 & 0.602 \\
}

\newcommand{\TabDomainBody}{%
Wikipedia & -- & Base model & 2.231 & 1.158 & 2.383 & 0.0 \\
\cmidrule(lr){2-7}
 & 20M & Datastore & 2.197 & 1.156 & 2.385 & 0.5 \\
 & 20M & CPT & 2.189 & 1.178 & 2.419 & 3.2 \\
 & 20M & CPT + store & 2.179 & 1.179 & 2.422 & 3.7 \\
 & 20M & FineWeb CPT & 2.396 & 1.330 & 2.362 & 185.8 \\
 & 20M & FineWeb CPT + store & 2.264 & 1.328 & 2.364 & 186.3 \\
\cmidrule(lr){2-7}
 & 100M & Datastore & 2.168 & 1.156 & 2.384 & 2.7 \\
 & 100M & CPT & 2.171 & 1.215 & 2.427 & 15.8 \\
 & 100M & CPT + store & 2.137 & 1.218 & 2.429 & 18.5 \\
\midrule
Code & -- & Base model & 1.158 & 2.231 & 2.383 & 0.0 \\
\cmidrule(lr){2-7}
 & 20M & Datastore & 1.151 & 2.226 & 2.388 & 0.5 \\
 & 20M & CPT & 1.152 & 2.249 & 2.413 & 3.1 \\
 & 20M & CPT + store & 1.151 & 2.249 & 2.417 & 3.7 \\
 & 20M & FineWeb CPT & 1.330 & 2.396 & 2.362 & 185.8 \\
 & 20M & FineWeb CPT + store & 1.265 & 2.336 & 2.366 & 186.3 \\
\cmidrule(lr){2-7}
 & 100M & Datastore & 1.124 & 2.226 & 2.387 & 2.7 \\
 & 100M & CPT & 1.146 & 2.287 & 2.453 & 15.8 \\
 & 100M & CPT + store & 1.121 & 2.286 & 2.455 & 18.5 \\
}

\newcommand{\DomainCodeCptSmall}{0.005}
\newcommand{\DomainCodeCptLarge}{0.012}
\newcommand{\DomainForgetMin}{0.02}
\newcommand{\DomainForgetMax}{0.07}

\newcommand{\TabCptBody}{%
Val NLL ($\downarrow$) & FineWeb & 2.373 & 2.337 \\
Val NLL ($\downarrow$) & Wikipedia & 2.294 & 2.460 \\
Val NLL ($\downarrow$) & Code & 1.223 & 1.434 \\
\midrule
FineWeb NLL ($\downarrow$) & alone & 2.383 & 2.362 \\
 & + FW 20M & 2.359 & 2.347 \\
 & + FW 100M & 2.358 & 2.347 \\
\midrule
Wikipedia NLL ($\downarrow$) & alone & 2.231 & 2.396 \\
 & + FW 20M & 2.213 & 2.384 \\
 & + FW 100M & 2.212 & 2.383 \\
\midrule
PopQA (\%, $\uparrow$) & alone & 34.0 & 34.1 \\
 & + FineWeb & 35.5 & 34.7 \\
 & + Wikipedia & 38.1 & 35.2 \\
\midrule
Zero-shot, knowledge (\%, $\uparrow$) & alone & 66.3 & 66.4 \\
 & + FineWeb & 69.3 & 66.2 \\
 & + Wikipedia & 65.9 & 66.6 \\
\midrule
Zero-shot, commonsense (\%, $\uparrow$) & alone & 68.7 & 69.0 \\
 & + FineWeb & 69.8 & 69.3 \\
 & + Wikipedia & 69.1 & 69.1 \\
\midrule
Fine-tuned, knowledge (\%, $\uparrow$) & alone & 79.5 & 79.5 \\
 & + FineWeb & 79.6 & 79.6 \\
 & + Wikipedia & 79.4 & 79.5 \\
\midrule
Fine-tuned, commonsense (\%, $\uparrow$) & alone & 78.0 & 77.8 \\
 & + FineWeb & 77.7 & 77.9 \\
 & + Wikipedia & 77.7 & 77.7 \\
}
\newcommand{\CptFwGainBase}{0.024}
\newcommand{\CptFwGainCpt}{0.014}
\newcommand{\CptKnowBase}{3.0}
\newcommand{\CptKnowCpt}{-0.2}

\def\TabGradMemCodeBody{%
Base Qwen3-1.7B & 1.158 & 2.231 & 2.383\\
\midrule
\multicolumn{4}{@{}l}{\emph{Final layer}}\\
\quad kNN-LM (one-hot, probs) & 1.167 & 2.267 & 2.417\\
\quad Gradient $e_y-p$, logits & 1.155 & 2.232 & 2.385\\
\multicolumn{4}{@{}l}{\emph{Gradient memory at \textit{o\_proj}}}\\
\quad Layer 2 (centered keys) & 1.160 & 2.231 & 2.384\\
\quad Layer 9 (centered keys) & 1.158 & 2.231 & 2.383\\
\quad Layer 9 (unit-norm keys) & 1.157 & 2.231 & 2.383\\
\quad Layer 16 (centered keys) & 1.156 & 2.231 & 2.383\\
\multicolumn{4}{@{}l}{\emph{Global steps}}\\
\quad 1 full-batch step, L9 & 1.148 & 2.234 & 2.385\\
\quad 1 full-batch step, L2/9/16 & 1.146 & 2.233 & 2.385\\
\quad CPT of all weights & 1.152 & 2.249 & 2.413\\
\multicolumn{4}{@{}l}{\emph{Online mixture with \method{}}}\\
\quad Base + 16 passages & 1.151 & 2.221 & 2.383\\
\quad Base + 1 step (L2/9/16) & 1.149 & 2.232 & 2.384\\
\quad Base + 16 passages + 1 step & 1.146 & 2.221 & 2.382\\
}

\def\TabGradMemTasksBody{%
Base Qwen3-1.7B & 33.95 & 66.30 & 68.68 & 1.74\\
\midrule
\multicolumn{5}{@{}l}{\emph{20M Wikipedia datastore}}\\
\quad kNN-LM (output) & 34.00 & 66.10 & 68.70 & 1.80\\
\quad RALM top-1 (1 passage) & 33.40 & 63.43 & 67.86 & 1.87\\
\quad \method{} (kNN + 16 passages) & \textbf{38.07} & 65.87 & 69.15 & \textbf{1.72}\\
\quad GM L9 ($c=0.05$) & 34.42 & 66.15 & 69.06 & 1.74\\
\quad GM L9 ($c=0.02$) & 34.23 & 66.88 & 68.93 & 1.74\\
\quad Global 1-step L9 ($c=0.15$) & 34.60 & \textbf{66.95} & \textbf{69.20} & 1.74\\
\addlinespace[2pt]\multicolumn{5}{@{}l}{\emph{20M FineWeb datastore}}\\
\quad kNN-LM (output) & 33.77 & 66.42 & 68.48 & 1.80\\
\quad RALM top-1 (1 passage) & 32.92 & 67.95 & 68.29 & 1.86\\
\quad \method{} (kNN + 16 passages) & \textbf{35.45} & \textbf{69.28} & \textbf{69.84} & \textbf{1.72}\\
\quad GM L9 ($c=0.02$) & 33.88 & 66.55 & 68.86 & 1.74\\
\quad Global 1-step L9 ($c=0.05$) & 33.62 & 66.45 & 68.80 & 1.74\\
}

\def\TabNewsPostCutoffBody{%
Base model & 2.382 & 2.402 & 2.383 & 1.158\\
\midrule
\multicolumn{5}{@{}l}{\emph{Weight updates}}\\
\quad LoRA CPT~\citep{hu2022lora} & 2.293 & 2.327 & 2.419 & 1.169\\
\quad LoRA CPT + 50\% FineWeb replay & 2.280 & 2.320 & \textbf{2.381} & 1.160\\
\quad Full CPT~\citep{gururangan2020dont} & 2.162 & 2.256 & 2.475 & 1.209\\
\quad Full CPT + 50\% FineWeb replay & 2.157 & \textbf{2.253} & 2.388 & 1.197\\
\midrule \multicolumn{5}{@{}l}{\emph{Frozen weights: baselines}}\\
\quad kNN-LM~\citep{khandelwal2020knnlm} & 2.226 & 2.341 & 2.437 & 1.255\\
\quad kNN-LM, mid-layer keys & 2.190 & 2.349 & 2.497 & 1.358\\
\quad Concatenated RAG~\citep{ram2023incontext} & 2.122 & 2.294 & 2.412 & 1.178\\
\quad REPLUG~\citep{shi2024replug} & 2.174 & 2.312 & 2.396 & 1.162\\
\quad BMA~\citep{hoeting1999bma} & 2.155 & 2.318 & 2.382 & 1.154\\
\quad TTT-NN~\citep{hardt2024ttt} & 2.330 & 2.385 & 2.397 & 1.160\\
\quad GRACE~\citep{hartvigsen2023grace} & 2.362 & 2.387 & 2.386 & 1.159\\
\midrule \multicolumn{5}{@{}l}{\emph{Frozen weights: ours}}\\
\quad Gradient memory, layer 9 & 2.278 & 2.356 & 2.386 & 1.158\\
\quad Gradient memory, 5 layers & 2.204 & 2.318 & 2.405 & 1.176\\
\quad \method{}, base + passages & 2.126 & 2.302 & \textbf{2.381} & \textbf{1.153}\\
\quad \textbf{\method{}, base + passages + GM} & \textbf{2.075} & 2.264 & \textbf{2.381} & 1.155\\
}

\def\TabNewsAblationsBody{%
Base Qwen3-1.7B & 2.382 & 2.402 & 2.383 & 1.158\\
\midrule
\multicolumn{5}{@{}l}{\emph{Global-step \& baseline variants}}\\
\quad Global 1-step (layer 9) & 2.372 & 2.392 & 2.385 & 1.159\\
\quad Global 1-step (5 layers) & 2.366 & 2.387 & 2.392 & 1.163\\
\quad Concatenated RAG~\citep{ram2023incontext} (top-4 passages) & 2.162 & 2.314 & 2.410 & 1.173\\
\quad TTT-NN~\citep{hardt2024ttt} (1 step, all weights) & 2.375 & 2.398 & 2.389 & 1.158\\
\quad GRACE~\citep{hartvigsen2023grace} ($M{=}256$, $\tau{=}0.5$) & 2.329 & 2.362 & 2.408 & 1.194\\
\midrule \multicolumn{5}{@{}l}{\emph{Gradient Memory \& \method{} component ablations (ours)}}\\
\quad Gradient Memory (L9, no gate) & 2.276 & 2.348 & 2.395 & 1.166\\
\quad Gradient Memory (L16, no gate) & 2.251 & 2.360 & 2.403 & 1.187\\
\quad \method{} (base + GM L9) & 2.269 & 2.340 & 2.384 & 1.158\\
\quad \method{} (base + GM 5L) & 2.195 & 2.305 & 2.385 & 1.159\\
\quad \method{} (16 passages + GM 5L, gated, shared search, int8) & 2.082 & 2.272 & 2.381 & 1.154\\
\quad \method{} (16 passages + GM 5L, gated, shared search, 1-bit) & 2.085 & 2.273 & 2.381 & 1.153\\
}

\def\TabGpt2ReplicationBody{%
Base GPT-2 Large & 2.678 & 2.702 & 2.809 & 2.519\\
\midrule
\multicolumn{5}{@{}l}{\emph{Parametric adaptation (1 epoch)}}\\
\quad LoRA CPT~\citep{hu2022lora} & 2.433 & 2.479 & 2.806 & \textbf{2.410}\\
\quad Full CPT (all weights) & \textbf{2.290} & \textbf{2.398} & 2.854 & 2.417\\
\addlinespace[2pt]\multicolumn{5}{@{}l}{\emph{Non-parametric baselines}}\\
\quad Global 1-step (5L) & 2.642 & 2.668 & 2.814 & 2.468\\
\quad kNN-LM~\citep{khandelwal2020knnlm} & 2.359 & 2.561 & 2.914 & 2.755\\
\addlinespace[2pt]\multicolumn{5}{@{}l}{\emph{Ours (frozen weights)}}\\
\quad GM 5L & 2.457 & 2.586 & 2.813 & 2.466\\
\quad \method{} (16 passages) & 2.537 & 2.652 & 2.790 & 2.487\\
\quad \textbf{\method{} (16 passages + GM 5L)} & 2.392 & 2.543 & \textbf{2.776} & 2.441\\
}
\def\TabSpectralRankBody{%
News-2026-09 (post-cutoff) & 0.74 & 708 & 28.0\% & 52.1\% & 21\%\\
Wikipedia (stylistic shift) & 0.48 & 1,362 & 14.1\% & 38.7\% & 72\%\\
Python code (in-dist.) & 0.45 & 1,490 & 11.3\% & 36.4\% & --\\
FineWeb-Edu (in-dist.) & 0.46 & 1,612 & 9.4\% & 32.2\% & --\\
}

\def\TabComputeCostBody{%
Base Qwen3-1.7B & -- & 1.0$\times$ & -- & 2.402 & 2.383\\
\midrule
LoRA CPT & 3.1 & 1.0$\times$ & 35\,MB & 2.327 & 2.419\\
Full CPT & 3.0 & 1.0$\times$ & 3.4\,GB & 2.256 & 2.475\\
\midrule
kNN-LM ($\lambda{=}0.10$) & 0.5 & 8.7$\times$ & 5.2\,GB & 2.341 & 2.437\\
GM L9 & 1.3 & 7.4$\times$ & 51\,GB & 2.356 & 2.386\\
GM 5L & 1.4 & 33.0$\times$ & 256\,GB & 2.318 & 2.405\\
\method{} (16 passages) & 0.01 & 25.7$\times$ & 117\,MB & 2.302 & 2.381\\
\method{} (16 passages + GM 5L) & 1.4 & 57.8$\times$ & 257\,GB & 2.264 & 2.381\\
}

\def\CostGmFiveX{33.0}
\def\CostMorsFullX{58}
\def\CostMorsDocsX{26}

\def\TabSizeBody{%
Qwen3-0.6B & 2.678 & \textbf{2.319} & 4.6$\times$ & 2.697 & \textbf{2.534} & 1.9$\times$ & 2.502 & \textbf{2.451} & 1.2$\times$ & $-0.002$ & 28.6 & \textbf{31.3} & 1.8$\times$\\
Qwen3-1.7B & 2.382 & \textbf{2.075} & $\geq$5.5$\times$ & 2.402 & \textbf{2.264} & 2.2$\times$ & 2.231 & \textbf{2.191} & 1.3$\times$ & $-0.003$ & 34.0 & \textbf{38.3} & 2.0$\times$\\
Qwen3-4B & 2.220 & \textbf{1.933} & $\geq$4.6$\times$ & 2.239 & \textbf{2.114} & $\geq$2.0$\times$ & 2.076 & \textbf{2.032} & 1.2$\times$ & $-0.005$ & 40.0 & \textbf{43.7} & 1.6$\times$\\
Qwen3-8B$^\dagger$ & 2.096 & -- & -- & 2.118 & -- & -- & 1.926 & -- & -- & -- & 45.1 & -- & --\\
}

\def\SizeEffNewsCleanZeroSix{1.9}
\def\SizeEffNewsCleanOneSeven{2.2}

\def\TabEffParetoBody{%
\multicolumn{9}{@{}l}{\emph{Reference baselines (Qwen3-1.7B, 20M News-2026; \cref{tab:news2026} and \cref{tab:cost})}}\\
Base Qwen3-1.7B & 2.382 & 2.402 & 2.383 & 1.158 & 1.0$\times$ & 1.0$\times$ & -- & --\\
LoRA CPT ($r{=}16$) & 2.293 & 2.327 & 2.419 & 1.169 & 1.0$\times$ & 1.0$\times$ & 35\,MB & --\\
Full CPT (1 epoch) & 2.162 & 2.256 & 2.475 & 1.209 & 1.0$\times$ & 1.0$\times$ & 3.4\,GB & --\\
\method{} (16 separate passages) & 2.126 & 2.302 & \textbf{2.381} & \textbf{1.153} & 25.7$\times$ & 25.7$\times$ & 117\,MB & --\\
\method{} (16 passages + 5L GM, uncompressed) & 2.075 & 2.264 & \textbf{2.381} & 1.155 & 57.8$\times$ & 57.8$\times$ & 257\,GB & --\\
\midrule\multicolumn{9}{@{}l}{\emph{Compact \method{} pools (base + concatenated top-$k$; no gradient memory)}}\\
\method{} (concat-4) & 2.161 & 2.312 & 2.384 & 1.155 & 5.06$\times$ & 4.92$\times$ & 117\,MB & --\\
\quad + MiniLM gate ($q{=}0.10$) & 2.169 & 2.321 & 2.383 & 1.158 & 4.55$\times$ & 1.14$\times$ & 117\,MB & --\\
\method{} (concat-8) & 2.121 & 2.293 & 2.384 & 1.155 & 8.98$\times$ & 8.86$\times$ & 117\,MB & --\\
\quad + MiniLM gate ($q{=}0.05$) & 2.127 & 2.299 & 2.383 & 1.158 & 8.34$\times$ & 1.65$\times$ & 117\,MB & --\\
\method{} (concat-16) & 2.092 & 2.275 & 2.384 & 1.156 & 18.69$\times$ & 18.15$\times$ & 117\,MB & --\\
\midrule\multicolumn{9}{@{}l}{\emph{Compact \method{} + compressed GM (base + concat-$k$ + GM, $\tau{=}0.7$; exact-key NLL, fp16 and analytical PQ64 storage)}}\\
Concat-4 + 1L 1-bit GM & 2.127 & 2.288 & 2.383 & 1.155 & 12.4$\times$ & 12.3$\times$ & 15.5\,GB & 6.6\,GB\\
Concat-8 + 1L 1-bit GM & 2.097 & 2.273 & 2.383 & 1.155 & 16.3$\times$ & 16.2$\times$ & 15.5\,GB & 6.6\,GB\\
Concat-8 + Shared-L9 5L GM & 2.076 & 2.262 & 2.383 & 1.155 & 17.8$\times$ & 17.7$\times$ & 36.2\,GB$^\dagger$ & 27.2\,GB$^\dagger$\\
Concat-16 + Shared-L9 5L GM & \textbf{2.056} & \textbf{2.250} & 2.383 & 1.155 & 27.5$\times$ & 27.0$\times$ & 36.2\,GB$^\dagger$ & 27.2\,GB$^\dagger$\\
}
\def\TabEffGmBody{%
\multicolumn{7}{@{}l}{\emph{Layer-9 value quantization (100\% tokens, $k{=}64$, $\tau{=}0.7$; exact-key NLL, fp16 and analytical PQ64 storage)}}\\
\quad int8 (baseline) & 2.273 & 2.346 & 2.385 & 1.158 & 51.2\,GB & 42.3\,GB\\
\quad int4 (2$\times$ smaller values) & 2.273 & 2.346 & 2.385 & 1.158 & 30.8\,GB & 21.8\,GB\\
\quad int2 (4$\times$ smaller values) & 2.273 & 2.345 & 2.385 & 1.158 & 20.5\,GB & 11.6\,GB\\
\quad 1-bit sign + fp16 scale (8$\times$) & 2.273 & 2.348 & 2.386 & 1.158 & 15.4\,GB & 6.4\,GB\\
\quad int8, $k{=}16$ & 2.265 & 2.353 & 2.387 & 1.158 & 51.2\,GB & 42.3\,GB\\
\midrule\multicolumn{7}{@{}l}{\emph{Token subsampling at layer 9 (int8 values, $k{=}64$, $\tau{=}0.7$)}}\\
\quad Top-25\% $\|\,b_i\,\|$ (5M tokens) & 2.312 & 2.363 & 2.385 & 1.158 & 12.8\,GB & 10.6\,GB\\
\quad Top-25\% CE loss (5M tokens) & 2.326 & 2.375 & 2.384 & 1.158 & 12.8\,GB & 10.6\,GB\\
\quad Uniform random 10\% (2M tokens) & 2.322 & 2.369 & 2.384 & 1.158 & 5.1\,GB & 4.2\,GB\\
\quad Top-10\% $\|\,b_i\,\|$ (2M tokens) & 2.338 & 2.377 & 2.384 & 1.158 & 5.1\,GB & 4.2\,GB\\
\quad Top-10\% CE loss (2M tokens) & 2.347 & 2.381 & 2.384 & 1.158 & 5.1\,GB & 4.2\,GB\\
\midrule\multicolumn{7}{@{}l}{\emph{Shared layer-9 search \& $\tau{=}0.7$ gate across layers (1-bit value storage$^\dagger$)}}\\
\quad Layer 9 alone & 2.277 & 2.349 & 2.385 & 1.158 & 15.4\,GB & 6.4\,GB\\
\quad Layers 9 and 16 & 2.245 & 2.338 & 2.386 & 1.158 & 20.6\,GB & 11.6\,GB\\
\quad Layers 9, 16, and 23 & 2.222 & 2.343 & 2.389 & 1.158 & 25.7\,GB & 16.8\,GB\\
\quad All 5 layers (8.81$\times$ vs.\ 33.0$\times$) & \textbf{2.218} & 2.336 & 2.387 & 1.158 & 36.0\,GB & 27.1\,GB\\
\quad All 5, 1-bit values (measured) & 2.219 & \textbf{2.329} & 2.386 & 1.158 & 36.0\,GB & 27.1\,GB\\
\quad All 5 + 50\% entropy skip & 2.247 & 2.343 & 2.385 & 1.158 & 36.0\,GB & 27.1\,GB\\
\quad All 5 + 70\% entropy skip (31\% searched) & 2.280 & 2.355 & 2.384 & 1.158 & 36.0\,GB & 27.1\,GB\\
}
\def\TabEffLatBody{%
\multicolumn{4}{@{}l}{\emph{Prefill (512$\times$257 tok, batch 8; base 12.56\,s)}}\\
GM 1L, 100\%, $k{=}64$ (host) & 92.5\,s & 7.36$\times$ & baseline\\
GM 1L, 25\%, $k{=}64$ (host) & 36.6\,s & 2.91$\times$ & 2.5$\times$ faster\\
GM 1L, 10\%, $k{=}64$ (host) & 25.8\,s & 2.05$\times$ & 3.6$\times$ faster\\
GM 1L, 10\%, $k{=}16$ (GPU) & 20.5\,s & 1.63$\times$ & 4.5$\times$ faster\\
GM 1L, 5\%, $k{=}16$ (GPU) & 16.7\,s & 1.33$\times$ & 5.5$\times$ faster\\
Shared 5L, 100\%, $k{=}64$ & 110.6\,s & 8.81$\times$ & 3.7$\times$ vs.\ 33$\times$\\
Shared 5L, 10\%, $k{=}16$ (GPU) & 21.0\,s & 1.67$\times$ & 20$\times$ vs.\ 33$\times$\\
\midrule\multicolumn{4}{@{}l}{\emph{KV-cached decode (single-stream, 256 prompt, 128 gen)}}\\
1.7B plain, batch 1 & 41.4\,ms/t & 1.00$\times$ & prefill 52\,ms\\
1.7B + \method{} concat-4, batch 2 & 42.9\,ms/t & 1.04$\times$ & prefill 344\,ms\\
1.7B + \method{} concat-8, batch 2 & 49.0\,ms/t & 1.18$\times$ & prefill 805\,ms\\
1.7B + GM 1L 100\% host & 162.3\,ms/t & 3.92$\times$ & PCIe-bound\\
1.7B + GM 1L 10\% GPU & 44.4\,ms/t & 1.07$\times$ & beats 4B\\
4B plain, batch 1 & 49.4\,ms/t & 1.19$\times$ & prefill 64\,ms\\
}
\def\TabComputeCostCompactBody{%
\midrule
\method{} (concat-8) & 0.01 & 9.0$\times$ & 117\,MB & 2.293 & 2.384\\
\quad + GM L9, 1-bit & 1.3 & 16.3$\times$ & 15.5\,GB & 2.273 & 2.383\\
\quad + GM 5L, 1-bit, shared search & 2.1$^*$ & 17.8$\times$ & 36.2\,GB & 2.262 & 2.383\\
}
\def\EffConcatFourX{5.06}

\def\EffConcatFourGateFwX{1.14}
\def\EffConcatFourGateCodeX{1.01}
\def\EffConcatEightClean{2.293}
\def\EffConcatEightX{8.98}

\def\EffSharedFiveX{8.81}
\def\EffSharedFiveClean{2.336}
\def\EffSharedFiveFwDiff{+0.004}
\def\EffSignOneClean{2.348}
\def\EffIntTwoClean{2.345}
\def\EffIntEightClean{2.346}
\def\EffSignOneFpGB{15.4}
\def\EffSignOnePqGB{6.4}
\def\EffSharedFiveFpGB{36.2}
\def\EffSharedFivePqGB{27.2}
\def\EffRandTenClean{2.369}
\def\EffGnormTenClean{2.377}
\def\EffLossTenClean{2.381}
\def\EffThreeClean{2.262}
\def\EffThreeAll{2.076}
\def\EffThreeX{17.8}
\def\EffThreeSixteenClean{2.250}

\def\EffThreeIntEightClean{2.261}
\def\EffSharedFiveSignClean{2.329}

\def\EffDecodeConcatFourMs{42.9}
\def\EffDecodeConcatEightMs{49.0}
\def\EffDecodeGpuGmMs{44.4}
\def\EffDecodeHostGmMs{162.3}
\def\EffDecodeFourBMs{49.4}
\def\EffEntSkipFiveClean{2.343}

\def\TabGradBankBody{%
Base Qwen3-1.7B & -- & -- & 2.382 & 2.402 & 2.383 & 1.158\\
\midrule
\multicolumn{7}{@{}l}{\emph{Document-level gradient bank (ReGrad-style, no meta-learning; 47{,}761 chunks)}}\\
\quad L9 LoRA-16 ($K{=}1$) & 6.4\,GB & 3.2\,GB & 2.372 & 2.401 & 2.386 & 1.160\\
\quad L9 LoRA-16 ($K{=}4$) & 6.4\,GB & 3.2\,GB & 2.364 & 2.397 & 2.384 & 1.159\\
\quad L9 LoRA-16 ($K{=}16$) & 6.4\,GB & 3.2\,GB & 2.360 & 2.390 & 2.384 & 1.159\\
\quad L9 LoRA-16 ($K{=}16$) + \method{} (base) & 6.4\,GB & 3.2\,GB & 2.355 & 2.386 & 2.384 & 1.159\\
\quad L9 full-rank ($K{=}1$) & 401\,GB & -- & 2.372 & 2.402 & 2.385 & 1.159\\
\quad L9 full-rank ($K{=}4$) & 401\,GB & -- & 2.362 & 2.397 & 2.385 & 1.158\\
\quad L9 full-rank ($K{=}16$) & 401\,GB & -- & 2.357 & 2.388 & 2.384 & 1.158\\
\quad L9 full-rank ($K{=}16$, per-window norm) & 401\,GB & -- & 2.355 & 2.384 & 2.389 & 1.160\\
\quad L9 full-rank ($K{=}16$) + \method{} (base) & 401\,GB & -- & 2.351 & 2.383 & 2.384 & 1.158\\
\quad 5-layer full-rank ($K{=}4$) & 2.00\,TB & -- & 2.344 & 2.393 & 2.390 & 1.159\\
\quad 5-layer full-rank ($K{=}16$) & 2.00\,TB & -- & 2.333 & 2.378 & 2.390 & 1.159\\
\quad 5-layer full-rank ($K{=}16$) + \method{} (base) & 2.00\,TB & -- & 2.327 & 2.372 & 2.384 & 1.158\\
\midrule
\multicolumn{7}{@{}l}{\emph{Token-level Gradient Memory ($\tau{=}0.7$; exact-key NLL)}}\\
\quad L9 GM (10\% top-$\|b\|$, 1-bit) & 1.5\,GB & 0.64\,GB & 2.338 & 2.375 & 2.384 & 1.158\\
\quad L9 GM (10\% uniform, int8) & 5.1\,GB & 4.2\,GB & 2.322 & 2.369 & 2.384 & 1.158\\
\quad L9 GM (100\% tokens, 1-bit) & 15.4\,GB & 6.4\,GB & 2.273 & 2.348 & 2.386 & 1.158\\
\quad L9 GM (100\% tokens, int8) & 51.2\,GB & 42.3\,GB & 2.273 & 2.346 & 2.385 & 1.158\\
\quad 5-layer GM (shared L9, 1-bit) & 36.0\,GB & 27.1\,GB & \textbf{2.219} & \textbf{2.329} & 2.386 & 1.158\\
}
\def\GradBankNDocs{47,761}

\def\TabNewsCptReplayBody{%
Base Qwen3-1.7B & 2.382 & 2.402 & 2.383 & 1.158 \\
\midrule
Full CPT (lr $3\times 10^{-6}$) & 2.277 & 2.318 & 2.403 & 1.164 \\
Full CPT (lr $1\times 10^{-5}$) & 2.219 & 2.283 & 2.431 & 1.176 \\
Full CPT (lr $3\times 10^{-5}$, seed 0) & 2.162 & 2.256 & 2.475 & 1.209 \\
Full CPT (lr $3\times 10^{-5}$) + 50\% FW replay & 2.157 & 2.253 & 2.388 & 1.197 \\
Full CPT (lr $1\times 10^{-4}$) & 2.111 & 2.245 & 2.565 & 1.303 \\
Full CPT (lr $3\times 10^{-5}$, 3 epochs) & 2.125 & 2.270 & 2.528 & 1.282 \\
Full CPT (3 epochs) + 50\% FW replay & 2.114 & 2.258 & 2.391 & 1.252 \\
LoRA $r{=}16$ (lr $1\times 10^{-4}$, seed 0) & 2.293 & 2.327 & 2.419 & 1.169 \\
LoRA $r{=}16$ (lr $3\times 10^{-4}$) & 2.254 & 2.307 & 2.442 & 1.179 \\
LoRA $r{=}16$ (lr $1\times 10^{-4}$) + 50\% FW replay & 2.280 & 2.320 & 2.381 & 1.160 \\
\midrule
Full CPT (lr $3\times 10^{-5}$, 3-seed mean) & 2.162 & 2.257 & 2.476 & 1.210 \\
\quad Standard deviation & 0.000 & 0.001 & 0.000 & 0.001 \\
LoRA $r{=}16$ (lr $1\times 10^{-4}$, 3-seed mean) & 2.293 & 2.327 & 2.419 & 1.169 \\
\quad Standard deviation & 0.000 & 0.000 & 0.000 & 0.000 \\
}

\def\TabNewsQaBody{%
Base Qwen3-1.7B & 66.7 & 67.7 & 66.0 & 37.4 & 2.8 & 11.5 \\
\midrule
Full CPT (lr $3\times 10^{-5}$) & 74.1 & 82.4 & 68.5 & 46.6 & 6.9 & 19.7 \\
Full CPT + 50\% FW replay & 74.3 & 83.1 & 68.3 & 47.1 & 6.2 & 19.4 \\
LoRA $r{=}16$ CPT & 68.9 & 71.0 & 67.5 & 39.3 & 4.0 & 13.9 \\
LoRA $r{=}16$ + 50\% FW replay & 70.3 & 73.7 & 68.0 & 40.7 & 4.7 & 16.0 \\
GM L9 ($\tau{=}0.7$) & 67.6 & 70.0 & 66.0 & 39.1 & 3.2 & 12.8 \\
GM 5L ($\tau{=}0.7$) & 70.7 & 75.4 & 67.5 & 40.7 & -- & -- \\
\method{} (base + GM 5L) & 71.0 & 75.7 & 67.8 & 41.3 & -- & -- \\
Top-1 RALM & 75.1 & 88.8 & 65.8 & 53.5 & -- & -- \\
Concat-4 RAG & 78.4 & 96.8 & 66.0 & 59.6 & 23.3 & 37.4 \\
Concat-8 RAG & 77.9 & \textbf{97.3} & 64.8 & 60.3 & \textbf{23.5} & \textbf{38.0} \\
REPLUG (16 passages) & 80.2 & 96.3 & 69.3 & 60.2 & 22.7 & 35.3 \\
\method{} (base + 16 passages) & \textbf{80.9} & 96.5 & \textbf{70.4} & \textbf{61.7} & 23.1 & 37.0 \\
\method{} (base + concat-8) & 79.1 & \textbf{97.3} & 66.8 & 61.4 & 23.2 & 37.4 \\
\method{} (base + 16 passages + GM 5L) & 80.4 & 96.0 & 69.8 & 61.5 & -- & -- \\
\method{} (base + concat-8 + GM 5L) & 79.4 & 97.0 & 67.5 & 61.3 & -- & -- \\
}

\def\TabCrossDomainCBody{%
$c=0.02$ (Wiki) & $-0.075$ & $-0.121$ & $-0.028$ & $-0.040$ \\
$c=0.05$ (News) & $-0.084$ & $-0.137$ & $-0.011$ & $-0.041$ \\
$c=0.10$ (high) & $-0.029$ & $-0.138$ & $+0.054$ & $-0.038$ \\
\midrule
Multi-$c$ \method{}, no tuning & -- & \textbf{$-0.141$} & -- & \textbf{$-0.041$} \\
}

\def\BestTttClean{2.383}

\def\BestTttMs{1245}

\def\FullCptSeedCleanSd{0.001}

\def\NewsQaBaseIn{67.7}

\def\NewsQaBaseOut{66.0}

\def\NewsQaConcateightRagEm{23.5}
\def\NewsQaConcateightRagFone{38.0}

\def\NewsQaFullCptReplayfiftyEm{6.2}
\def\NewsQaFullCptReplayfiftyFone{19.4}

\def\NewsQaFullCptReplayfiftyIn{83.1}
\def\NewsQaFullCptReplayfiftyMean{61.0}
\def\NewsQaFullCptReplayfiftyOut{68.3}

\def\NewsQaGmFivelDiff{+4.0}

\def\NewsQaGmFivelDiffIn{+7.7}

\def\NewsQaMorsDocssixteenDiffIn{+28.8}

\def\NewsQaMorsDocssixteenEm{23.1}
\def\NewsQaMorsDocssixteenFone{37.0}

\def\NewsQaMorsDocssixteenIn{96.5}
\def\NewsQaMorsDocssixteenMean{70.2}
\def\NewsQaMorsDocssixteenOut{70.4}

\def\NewsQaN{1000}
\def\NewsQaNIn{403}

\def\WikiHundredFwGmDiff{+0.003}

\def\WikiHundredFwMorsDiff{-0.003}
\def\WikiHundredWikiBase{2.231}

\def\WikiHundredWikiGm{2.203}
\def\WikiHundredWikiGmDiff{-0.029}
\def\WikiHundredWikiMors{2.170}

\def\GmSeedN{3}

\def\SeedGmNineCleanSd{0.002}

\def\CompWeakDocs{0.024}
\def\CompWeakGm{0.057}
\def\CompWeakAdd{0.040}

\def\CompStrongAdd{0.027}

\def\RetrMiniMorsNews{2.130}

\def\RetrBmMorsNews{2.104}

\def\RetrBothMorsNews{2.091}

\def\EightBGmCleanGain{0.057}

\def\EightBGmFiveCleanGain{0.066}

\def\EightBMorsGmCleanGain{0.099}

\def\EightBMorsGmFiveCleanGain{0.107}

\def\EightBGmC{0.2}
\def\TabEightBGmBody{%
Base & 2.096 & 2.118 & 2.135 & 0.965 \\
\midrule
Concat.\ RAG (top-8) & 1.866 & 2.025 & $+0.031$ & $+0.011$ \\
GM L12 & 1.993 & 2.061 & $+0.005$ & $+0.016$ \\
GM L12, $\tau{=}0.7$ gate & 1.999 & 2.068 & $+0.001$ & $0.000$ \\
GM 5L & 1.944 & 2.052 & $+0.003$ & $+0.006$ \\
GM 5L, $\tau{=}0.7$ gate & 1.951 & 2.060 & $+0.002$ & $0.000$ \\
\method{}, 16 passages & 1.873 & 2.033 & $0.000$ & $-0.004$ \\
\quad + GM L12 & 1.855 & 2.019 & $-0.001$ & $-0.004$ \\
\quad + GM 5L & 1.835 & 2.011 & $-0.001$ & $-0.004$ \\
}

\def\GmWeakEightBMinilmGain{-0.2}

\def\GmWeakEightBMissGain{+3.5}

\def\GmWeakEightBRandGain{+8.4}

\def\GmWeakEightBBudgetGain{+4.5}

\def\GmWeakEightBNoneGain{+12.2}
\def\TabGmWeakRetBody{%
MiniLM top-16 & 96.5 & 96.0 & 97.0 & 96.8 \\
Top-16 without gold & 78.7 & 81.6 & 83.6 & 87.1 \\
16 random & 67.2 & 75.9 & 73.2 & 81.6 \\
Top-1, 32 tokens & 76.4 & 80.6 & 79.9 & 84.4 \\
None & 67.7 & 75.4 & 69.7 & 81.9 \\
}

\def\KcMorsDocsGmAdd{0.038}
\def\KcMorsDocsKnnFinalAdd{0.020}
\def\KcMorsDocsKnnFfnAdd{0.022}
\def\TabKnnMorsBody{%
Base & 2.382 & 2.402 & 2.383 & 1.158 \\
kNN-LM (final, $\lambda{=}0.2$) & 2.198 & 2.356 & $+0.119$ & $+0.202$ \\
kNN-LM (FFN-in, $\lambda{=}0.2$) & 2.190 & 2.349 & $+0.114$ & $+0.200$ \\
kNN-LM (final), gated & 2.191 & 2.381 & $+0.006$ & $0.000$ \\
kNN-LM (FFN-in), gated & 2.174 & 2.366 & $+0.005$ & $0.000$ \\
GM 5L & 2.204 & 2.318 & $+0.022$ & $+0.018$ \\
\midrule \method{} base + GM 5L & 2.195 & 2.305 & $+0.001$ & $+0.002$ \\
\method{} base + kNN-LM (final) & 2.146 & 2.351 & $+0.008$ & $+0.009$ \\
\method{} base + kNN-LM (FFN-in) & 2.138 & 2.346 & $+0.008$ & $+0.009$ \\
\midrule \method{} base + passages & 2.126 & 2.302 & $-0.003$ & $-0.005$ \\
\quad + GM 5L & 2.075 & 2.264 & $-0.002$ & $-0.003$ \\
\quad + kNN-LM (final) & 2.060 & 2.283 & $+0.003$ & $+0.001$ \\
\quad + GM 5L + kNN-LM (final) & 2.039 & 2.259 & $0.000$ & $-0.001$ \\
\quad + kNN-LM (FFN-in) & 2.056 & 2.280 & $+0.003$ & $+0.001$ \\
\quad + GM 5L + kNN-LM (FFN-in) & 2.036 & 2.258 & $0.000$ & $-0.001$ \\
}

\title{Retrieval as a Local Gradient Step for Language Models}
\author{Jiaxin Bai$^{1}$, Hongjun Xu$^{1}$, Jiaxuan Xiong$^{1}$, Haoyu Huang$^{2}$, Yisen Gao$^{2}$, Yufei Li$^{2}$, Zhongwei Xie$^{2}$, \\
\textbf{Hong Ting Tsang$^{2}$, Boyi Zhang$^{2}$, Qiao Xiao$^{2}$, Yue Guo$^{3}$, Zixuan Yuan$^{4}$, Jeff Z. Pan$^{5}$, Yangqiu Song$^{2}$} \\[0.3em]
$^{1}$Hong Kong Baptist University \quad $^{2}$The Hong Kong University of Science and Technology \\
$^{3}$Independent Researcher \quad $^{4}$The Hong Kong University of Science and Technology (Guangzhou) \\
$^{5}$University of Edinburgh \\[0.2em]
\texttt{baijiaxin@hkbu.edu.hk}}

\begin{document}
\maketitle

\begin{abstract}
Large language models lack knowledge of text written after their pretraining cutoff. Continued
pretraining (CPT) learns the new text but degrades unrelated domains, while retrieval keeps the
weights frozen but can hurt text that the datastore does not cover. Building on the duality between
one gradient step on a linear layer and a key--value lookup over the training tokens, we show that
local lookups gain 3--5$\times$ more than global steps at the same forgetting. We then propose
\emph{gradient memory}, which adds the stored loss gradients of each token's nearest neighbors to an
intermediate layer, and a Mixture of Retrieval Strategies (\method{}), which mixes the frozen model,
retrieved passages, and gradient memory online with teacher-forced loss provably within 0.021 nats
per token of the base model. On 2026 news that shares no 13-gram with the datastore, \method{}
obtains 95\% of the gain of CPT without forgetting.
\end{abstract}

\section{Introduction}

\begin{figure}[t!]
  \centering
  \includegraphics[width=0.88\columnwidth]{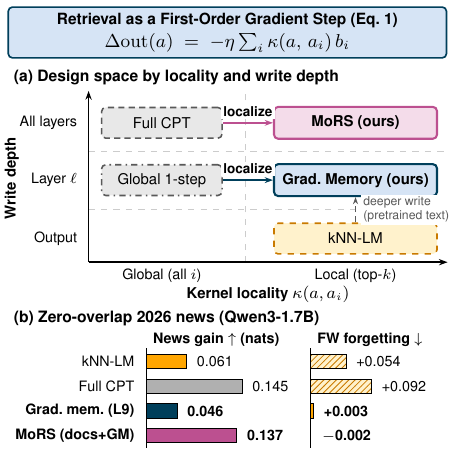}
  \caption{\textbf{Retrieval as a first-order gradient step.}
  \textbf{(a)}~Methods placed by kernel locality and write depth. Locality sets gain per unit of
  forgetting, while depth matters on pretraining-like text.
  \textbf{(b)}~Zero-overlap News-2026 gain and FineWeb forgetting on Qwen3-1.7B. Gated layer-9
  gradient memory eliminates almost all forgetting, and \method{} adds passages without forgetting.}
  \label{fig:motivation}
\end{figure}

Large language models (LLMs) are trained on a fixed corpus, so they lack knowledge of events after
their pretraining cutoff. A deployed model can absorb new text in two ways. The first updates the
weights with continued pretraining (CPT) or LoRA~\citep{hu2022lora}; CPT learns new text
well~\citep{gururangan2020dont}, but it is costly and forgets what the model knew about other
domains~\citep{mccloskey1989catastrophic,kirkpatrick2017ewc,luo2023empirical,ibrahim2024simple}. The
second keeps the weights frozen and retrieves from an external datastore at inference time.

Yet retrieval methods reading the same datastore behave very differently.
kNN-LM~\citep{khandelwal2020knnlm} mixes next-token distributions of similar stored contexts into
the output; it lowers in-domain perplexity, but it hurts off-domain text and rarely helps reasoning
or generation~\citep{xu2023why,wang2023knnlmgen,geng2025shallow}. Putting retrieved passages in the
prompt~\citep{ram2023incontext,shi2024replug} helps more, but it adds compute and degrades
predictions when passages are irrelevant. Test-time training on retrieved
neighbors~\citep{hardt2024ttt} backpropagates for every query and gains little. Two questions remain
open: why do these methods behave so differently, and when can retrieval replace a weight update
without forgetting?

To answer them, we revisit the duality between gradient descent and associative
memory~\citep{aizerman1964potential,irie2022dual}. For any linear layer $\mathrm{out} = Wa$ in a
frozen model, one gradient step on the datastore shifts the output for query $a$ by
\begin{equation}\label{eq:step}
  \Delta \mathrm{out}(a) = -\eta\textstyle\sum_i \langle a, a_i\rangle\, b_i,
\end{equation}
where $a_i$ is the layer input at stored token $i$ and $b_i=\partial L/\partial \mathrm{out}_i$ is
its next-token loss gradient (\cref{sec:theory}). A weight update is thus a lookup with keys $a_i$
and values $-\eta b_i$. Unlike prior uses for in-context
learning~\citep{dai2023gpt,vonoswald2023transformers} or kNN-MT~\citep{gao2023knnmt}, we apply this
view token by token across LLM layers directly on next-token loss. Datastore methods then vary along
two axes (\cref{fig:motivation}(a)): \emph{write depth}, from output-only kNN-LM to all-layer CPT,
and \emph{kernel locality}, from top-$k$ token lookups to global sums over all stored tokens that
also perturb unrelated queries. Local lookups gain 3--5$\times$ more than global steps at matched
forgetting, whereas write depth matters mainly on pretraining-like text (\cref{sec:systems}).

We therefore propose \emph{gradient memory} (GM), a local datastore method that writes
inside the network. One offline forward--backward pass of the frozen model indexes each token's layer
input as a key and its output gradient as a value; inference adds weighted neighbor gradients to an
intermediate layer with no weight updates or query backpropagation. We also propose \method{},
which mixes the base model, passages, and gradient memory per token via fixed-share
aggregation~\citep{herbster1998tracking}, keeping teacher-forced loss within \BoundPlain{} nats per
token of the base model.

We evaluate on post-cutoff 2026 English news, Wikipedia, FineWeb, and Python code using Qwen3 models
from 0.6B to 8B and GPT-2 Large. On news windows sharing no 13-gram with the datastore,
\method{} lowers NLL by 0.137 nats, reaching 95\% of the 0.145-nat gain of standard
CPT.\footnote{Per-token negative log-likelihood in nats, standard in scaling-law
studies~\citep{kaplan2020scaling,hoffmann2022chinchilla}; 0.01 nats is about 1\% in perplexity.}
Meanwhile, CPT raises FineWeb NLL by 0.092, whereas \method{} leaves FineWeb unchanged
(\cref{fig:motivation}(b)). Because retrieval shifts adaptation compute from offline training to
prompt prefill, \method{} is well suited to knowledge that updates faster than retraining. Our
contributions are:
\begin{itemize}[leftmargin=*]
\item We unify kNN-LM, passages, and weight updates via layer-wise gradient--lookup duality and show
that locality governs gain per unit of forgetting on new text, and depth matters mainly on
pretraining-like text (\cref{sec:theory}, \cref{sec:systems}).
\item We propose gradient memory, a training-free lookup that complements passages when
retrieval is weak at 1.7B and 8B (\cref{sec:gradmem}, \cref{sec:tasks}).
\item We propose \method{}, an online per-token mixture whose teacher-forced regret bound limits
off-domain forgetting and which yields \SizeEffNewsCleanZeroSix{}--\SizeEffNewsCleanOneSeven{}$\times$
equivalent model size (\cref{sec:method}, \cref{sec:where}).
\end{itemize}

\section{Related Work}

\paragraph{Retrieval-augmented models.} Prior systems often train retriever and LM jointly, including
REALM~\citep{guu2020realm}, RAG~\citep{lewis2020rag}, Atlas~\citep{izacard2023atlas},
RETRO~\citep{borgeaud2022retro,wang2023shall}, RA-DIT~\citep{lin2024radit}, and Memorizing
Transformers~\citep{wu2022memorizing}. We instead freeze the LM and retrieve at inference time.
Within frozen-model retrieval, kNN-LM~\citep{khandelwal2020knnlm,he2021efficient,zheng2021adaptive,drozdov2022neighbors}
mixes output distributions but rarely aids reasoning or
generation~\citep{xu2023why,wang2023knnlmgen,geng2025shallow}, whereas in-context methods prepend
passages~\citep{ram2023incontext,shi2024replug}. BERAG~\citep{chen2026berag} instead conditions on
individual passages with a trained prior and Bayesian posterior ensembling, without a frozen base
anchor, fixed-share switching, or gradient memory. Parametric RAG~\citep{su2025prag} trains a
per-document LoRA, ReGrad~\citep{su2026regrad} stores meta-learned per-document LoRA gradients, and
Memory Decoder~\citep{cao2025memorydecoder} and Cartridges~\citep{eyuboglu2025cartridges} distill a
corpus into a trained module or KV cache. Gradient memory requires no training, indexing per-token
gradients in one forward--backward pass.

\paragraph{Gradient descent as associative memory.} Viewing gradient updates as linear attention
originates in potential functions~\citep{aizerman1964potential} and connects to empirical
NTKs~\citep{jacot2018ntk,malladi2023kernel,domingos2020every} and fast
weights~\citep{irie2022dual,katharopoulos2020transformers,schlag2021linear,geva2021ffn,vonoswald2023transformers,akyurek2023learning,dai2023gpt}.
Unlike test-time training~\citep{hardt2024ttt,krause2018dynamic,sprechmann2018mbpa}, we compute
gradients once offline rather than backpropagating per query; data attribution
methods~\citep{koh2017influence,pruthi2020tracin,park2023trak,xia2024less} compare gradients without
updating predictions.

\paragraph{Model editing and continual learning.} Model editors also write inside the network.
They either edit the weights~\citep{meng2022rome,meng2023memit,mitchell2022mend} or train a codebook
that fires within a radius, as in GRACE~\citep{hartvigsen2023grace}. Meanwhile,
WISE~\citep{wang2024wise} routes edits to a side memory, and memory
layers~\citep{lample2019large,berges2024memory} add trainable lookups. Continual knowledge
learning~\citep{kirkpatrick2017ewc,jang2022ckl,yang2025synthetic,liska2022streamingqa,jang2022temporalwiki}
targets the same problem, and \citet{ovadia2024finetuning} find that retrieval beats fine-tuning for new facts. Beyond scaling
the datastores~\citep{shao2024massiveds,singh2026memorize}, we combine retrieval strategies with
bounded loss.

\section{Retrieval as a Gradient Step}
\label{sec:theory}

\begin{figure*}[t]
  \centering
  \includegraphics[width=0.92\textwidth]{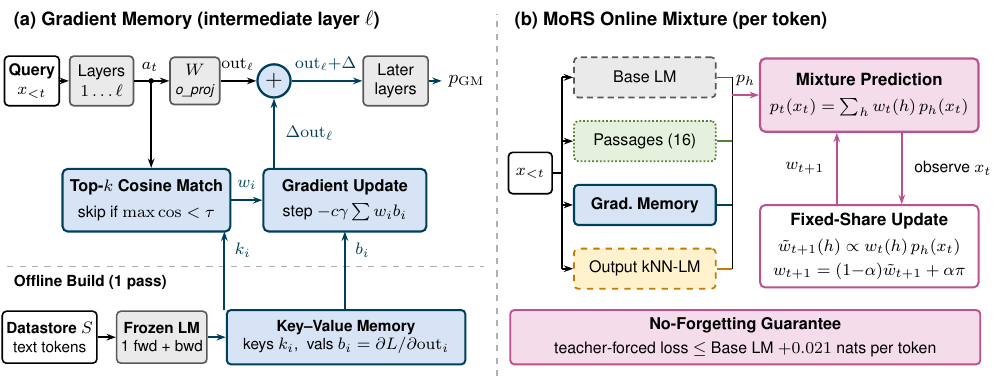}
  \caption{\textbf{Overview of gradient memory and \method{}.}
  \textbf{(a)}~One offline pass indexes projected layer-$\ell$ keys $k_i$ and gradients $b_i$; inference
  retrieves cosine-gated top-$k$ neighbors and injects $\Delta\mathrm{out}_\ell$.
  \textbf{(b)}~\method{} aggregates base, passages, and GM online via fixed-share updates
  with $\alpha=0.01$, bounding teacher-forced loss at $+0.021$ nats per token above base.}
  \label{fig:method}
\end{figure*}

\subsection{Dual Equivalence}

Consider any linear layer $\mathrm{out}=Wa$ inside a frozen LM and a datastore of tokens
$i=1,\dots,S$ with next-token cross-entropy loss $L=\sum_{i=1}^{S} L_i$. One forward--backward pass
records each token's input $a_i$ and output gradient $b_i = \partial L / \partial \mathrm{out}_i$.
Since $\nabla_W L = \sum_{i=1}^{S} b_i a_i^\top$, a single gradient step $W' = W - \eta \nabla_W L$
maps any query activation $a$ to
\begin{equation}\label{eq:dual}
  W'a = Wa - \eta \sum_{i=1}^{S} \langle a, a_i \rangle\, b_i.
\end{equation}
Defining $\Delta\mathrm{out}(a) = -\eta\sum_i \langle a, a_i\rangle b_i$ recovers \cref{eq:step}: a
weight update is an associative lookup $\sum_i \kappa(a, k_i)\, v_i$ with keys $k_i = a_i$, values
$v_i = -\eta b_i$, and linear kernel $\kappa(a, k) = \langle a, k \rangle$~\citep{aizerman1964potential,irie2022dual}.
Adding $\Delta\mathrm{out}(a)$ to the layer's output reproduces one full-batch step on that layer
exactly; applied across all linear layers at once, it matches to first order the linear-layer
empirical NTK update $-\eta \sum_i K(x, x_i)\nabla_{z_i} L_i$. Building on \cref{eq:dual},
\cref{sec:gradmem} localizes the linear kernel into a gated top-$k$ cosine lookup with RMS rescaling
across multiple layers in parallel.

\subsection{Design Space and Testable Hypotheses}
\label{sec:special}

\begin{table}[t]
\centering\scriptsize
\setlength{\tabcolsep}{2.2pt}
\begin{tabular}{@{}llll@{}}
\toprule
Method & Layer & Stored Value & Kernel \\
\midrule
kNN-LM~\citep{khandelwal2020knnlm} & output & $e_{y_i}$ (probs) & top-$k$ final \\
Residual kNN & output & $e_{y_i}-p_i$ & top-$k$ final \\
\textbf{Gradient memory (ours)} & any & gradient $b_i$ & top-$k$ inputs \\
Gradient bank~\citep{su2026regrad} & any & $\Delta W_d$ & top-$k$ docs \\
One full-batch step & any & gradient $b_i$ & global ($S$ tok.) \\
TTT-NN~\citep{hardt2024ttt} & every & recomputed & top-$k$ docs \\
In-context docs & every & implicit & text attention \\
Continued pretraining & every & recomputed & global, multi-step \\
\bottomrule
\end{tabular}
\caption{Datastore methods unified by write depth, stored value, and retrieval kernel in
\cref{eq:step}.}
\label{tab:cases}
\end{table}

As shown in \cref{tab:cases}, the existing methods can be placed by where they write, what they
store, and how locally they look up. For example, applying \cref{eq:dual} to the output projection $z = Uh$, with final state
$h$, predicted probabilities $p_i$, and one-hot target $e_{y_i}$, so that $b_i = p_i - e_{y_i}$, gives
\begin{equation}\label{eq:outstep}
  \Delta z(h) \;=\; \eta \sum_{i=1}^{S} \langle h, h_i \rangle\, (e_{y_i} - p_i).
\end{equation}
As \citet{gao2023knnmt} note for kNN-MT, standard kNN-LM~\citep{khandelwal2020knnlm} is close to
\cref{eq:outstep}. It differs in three details: it drops $-p_i$, uses a top-$k$ softmax, and mixes
probabilities instead of logits. Unlike a training step, it writes only at the output, so no later
layer can process its update. A write at layer $\ell$ instead enters the residual stream and every
later layer.

\paragraph{Testable hypotheses.}\label{sec:predictions} We test three hypotheses:
\begin{itemize}[leftmargin=*]
\item \textbf{H1 (Depth and Locality):} Writing inside the network should help more than writing at
the output, and local lookups should gain more than global steps at the same forgetting (\cref{sec:where},
\cref{sec:systems}).
\item \textbf{H2 (Gradient Effective Rank):} Let $r_{\mathrm{eff}} = \exp(H(\tilde\sigma^2))$ be
the effective rank~\citep{roy2007effective} of the stored-gradient Gram matrix $C_b=\sum_i b_i b_i^\top$,
where $\tilde\sigma^2$ are its eigenvalues normalized to sum to one and $H$ is Shannon entropy. Domains with higher
$r_{\mathrm{eff}}$ should gain more from a larger datastore, keep less of their gain in the top 32
principal components, and gain more from writing to several layers (\cref{sec:systems}).
\item \textbf{H3 (Facts, Not Skills):} Gradient memory and kNN-LM nudge predictions toward stored
tokens, and passages add context; none changes how the frozen model reasons. Retrieval should
therefore help language modeling and factual recall, but not reasoning, instruction following, or
free generation (\cref{sec:tasks}).
\end{itemize}

\section{Proposed Framework}

\subsection{Gradient Memory}
\label{sec:gradmem}

Gradient memory applies \cref{eq:step} at an intermediate layer $\ell$, the attention output
projection \textit{o\_proj}, restricted to each query's top-$k$ neighbors (\cref{fig:method}(a)).

\paragraph{Offline Build.} One forward--backward pass of the frozen model over the $S$ datastore
tokens records each token's layer
input $a_i$ and output gradient $b_i = \partial L/\partial\mathrm{out}_i$. A fixed random projection to
$d=256$ dimensions gives normalized keys $k_i = Pa_i/\|Pa_i\|_2$; 8-bit values $b_i$ take
2.5\,KB per token, or 770\,B as 1-bit signs (\cref{app:efficiency}).

\paragraph{Gated Lookup \& Injection.} For a query $a_t$ we retrieve the $k=64$ stored keys
$\mathcal{N}_k$ with the highest cosine similarity $s_i = \langle k_t, k_i \rangle$. If the best
match is below a threshold $\tau$, the query is far from the datastore and we add nothing;
otherwise we add
\begin{equation}\label{eq:gminject}
\begin{split}
  \Delta\mathrm{out}_\ell &= -c\,\gamma\sum_{i\in\mathcal{N}_k} w_i b_i, \\
  w_i &= \frac{\exp(s_i/T_{\mathrm{sm}})}{\sum_{j\in\mathcal{N}_k} \exp(s_j/T_{\mathrm{sm}})},
\end{split}
\end{equation}
where $\gamma=\mathrm{rms}_{\mathrm{out}}/\mathrm{rms}_{\mathrm{grad}}$ scales the retrieved sum
$\sum_{i\in\mathcal{N}_k} w_i b_i$ by its median RMS to match the layer output's median RMS, the
temperature is $T_{\mathrm{sm}} = \beta_{\mathrm{sm}}\tilde{s}_1$ with multiplier
$\beta_{\mathrm{sm}} = 0.3$ and $\tilde{s}_1$ the median top-1 similarity on the tuning split, and
the step size $c>0$ is the only tuned value (\cref{app:mech_sens}). Multi-layer writes apply
\cref{eq:gminject} at each layer in parallel. The gate is important when gradient memory runs alone;
inside \method{}, we drop it because the mixture weights silence gradient memory off-domain
(\cref{tab:news_controls}).

\subsection{Mixture of Retrieval Strategies (\method{})}
\label{sec:method}

Passages supply context, gradient memory helps without a prompt, and the base model is best
when retrieval is irrelevant; \method{} mixes all sources and learns online which to trust
(\cref{fig:method}(b)).

\paragraph{Pool \& Fixed-Share Update.} The pool holds the base model $p_{\mathrm{LM}}$, 16 passages
retrieved with MiniLM~\citep{wang2020minilm,reimers2019sbert} or BM25~\citep{robertson2009bm25} and read in separate passes
or in one concatenated pass (\cref{app:mors}, \cref{sec:cost}), gradient memory, and, in
controls, kNN-LMs. The next-token distribution is the weighted mixture
$p_t(x_t\mid x_{<t})=\sum_h w_t(h)\,p_h(x_t\mid x_{<t})$. After each token, every source's weight
is multiplied by the probability it gave that token, then a small share $\alpha=0.01$ is
redistributed according to the prior $\pi$, the fixed-share rule of
\citet{herbster1998tracking}; weights
restart at $w_1=\pi$ in every window:
\begin{align}\label{eq:mors_update}
  \tilde{w}_{t+1}(h) &\propto w_t(h)\,p_h(x_t\mid x_{<t}), \\
  w_{t+1}(h) &= (1{-}\alpha)\tilde{w}_{t+1}(h)+\alpha\pi(h). \nonumber
\end{align}
The multiplicative step quickly silences the sources that predict badly, and the
$\alpha\pi$ share lets a silenced source recover if the topic changes within the window. Regret is
how much worse an online method does than the best single choice in hindsight. As the weights use
only past tokens, the regret bound of \citet{herbster1998tracking} applies (\cref{prop:bound},
\cref{app:proof}). With the base model's prior weight
$\pi(\mathrm{LM})\ge 1/8$, \method{} is at most \BoundPlain{} nats per token worse than the base
model under teacher-forced scoring on any 193-token window.

\section{Experimental Setup}
\label{sec:setup}

\paragraph{Models and corpora.} We adapt Qwen3-1.7B-Base~\citep{qwen2025qwen3} to news from
after its pretraining cutoff. The datastore contains 20M tokens from
News-2026-09~\citep{liu2026continuousbench}, and a disjoint set of articles supplies the test and
tuning windows. Wikipedia provides a comparison on text closer to pretraining. We check
retention on FineWeb-Edu~\citep{penedo2024fineweb} and Python from
codeparrot-clean~\citep{tunstall2022natural}. We vary model size within the Qwen3 family and
replicate the news experiment on GPT-2 Large~\citep{radford2019gpt2}.

\paragraph{Adaptation methods.} We compare full continued pretraining and
LoRA~\citep{hu2022lora}, with and without FineWeb replay~\citep{ibrahim2024simple}, against methods
that adapt only at inference. In the latter group, GM L9 writes a cosine-gated update to the
attention output projection at layer 9 of Qwen3-1.7B. GM 5L writes to five layers and is ungated
unless specified. Gradient memory searches at each token; passage methods retrieve once from the
window prefix. We compare with kNN-LM~\citep{khandelwal2020knnlm} using output or FFN-input keys,
concatenated RAG~\citep{ram2023incontext}, REPLUG~\citep{shi2024replug}, and Bayesian model
averaging~\citep{hoeting1999bma}, which updates mixture weights without a fixed share. Test-time
training on neighbors~\citep{hardt2024ttt}, GRACE~\citep{hartvigsen2023grace}, and a ReGrad-style
document bank~\citep{su2026regrad} test other ways of applying local updates. Exact configurations
are in \cref{app:repro}.

\paragraph{Evaluation.} We retrieve from the prefix of each window and score next-token
negative log-likelihood on the remaining tokens. We tune on held-out text from the datastore
domain, then fix those settings for all test domains. Higher off-domain loss than the frozen
model counts as forgetting. To control for copying, the main news comparison excludes windows
that share a 13-gram with the store. MinHash deduplication gives the same
findings~\citep{broder1997minhash,lee2022dedup}. We treat differences below 0.005 nats as ties.

\section{Main Results}
\label{sec:where}

\begin{table*}[t]
\centering\footnotesize
\setlength{\tabcolsep}{8pt}
\begin{tabular}{@{}lrrrr@{}}
\toprule
& \multicolumn{2}{c}{News-2026 (in datastore)} & \multicolumn{2}{c}{Not in datastore} \\
\cmidrule(lr){2-3}\cmidrule(lr){4-5}
Method & All $\downarrow$ & Zero-ov.\ $\downarrow$ & FineWeb $\downarrow$ & Code $\downarrow$ \\
\midrule
\TabNewsPostCutoffBody
\bottomrule
\end{tabular}
\caption{Test NLL in nats of Qwen3-1.7B with a 20M-token News-2026 datastore, where lower is
better. ``Zero-ov.'': 181 windows sharing no 13-gram with the datastore. ``50\% FineWeb replay''
mixes 50\% FineWeb-Edu tokens into each CPT batch to curb forgetting. NLL above base on FineWeb or
Code is forgetting. Bold marks the best value in each column.}
\label{tab:news2026}
\end{table*}

\begin{figure}[t]
\centering
\includegraphics[width=\columnwidth]{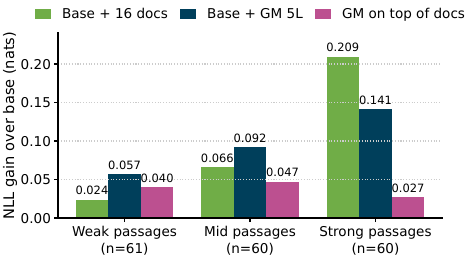}
\caption{NLL reduction relative to base Qwen3-1.7B, in nats, by tercile of passage gain on the zero-overlap
News-2026 test windows. ``Base + 16 docs'' and ``Base + GM 5L'' are \method{} with the base model
and that strategy; ``GM on top of docs'' is full \method{} minus base + 16 docs.}
\label{fig:gmcomplement}
\end{figure}

\subsection{Adapting to Post-Cutoff News}

Full continued pretraining improves predictions on news at the cost of higher loss on unrelated
text. In \cref{tab:news2026}, replay brings FineWeb loss close to the frozen baseline, but loss
still rises on Python, which is not replayed. Replay with LoRA limits that degradation at the
cost of a smaller news gain. \method{} retains access to the unmodified model at inference:
on windows without verbatim overlap, it gives 95\% of the loss reduction of full continued
pretraining without increasing loss on either off-domain test. Raising the learning rate moves
continued pretraining farther along the same trade-off rather than closing the retention gap.

\Cref{fig:gmcomplement} groups news windows by how much they benefit from passages alone.
In the weakest group, adding gradient memory saves another \CompWeakAdd{} nats per token,
more than the passages saved on their own. Replacing gradient memory with kNN-LM in the
same pool gives smaller gains on zero-overlap text. The difference between the sources
is clearer on GPT-2 Large, where gradient memory alone cuts loss more than the passage
pool does. The source swap and retriever controls are in \cref{app:mors}; the training
sweeps and GPT-2 Large replication are in \cref{app:news_baselines}.

At comparable storage, token-level gradient memory also improves on a bank of document
updates. The bank sums over every token in a chunk and therefore carries updates from
irrelevant text even if part of the retrieved chunk is useful. This is a distinction between
retrieving the right document and applying the right update within it.

\begin{table}[t]
\centering\scriptsize
\setlength{\tabcolsep}{2.2pt}
\begin{tabular}{@{}lrrrrr@{}}
\toprule
Method & GPU-h & Serve & Storage & Zero-ov.$\downarrow$ & FW $\downarrow$ \\
\midrule
\TabComputeCostBody
\TabComputeCostCompactBody
\bottomrule
\end{tabular}
\caption{Cost of adapting Qwen3-1.7B to the 20M News-2026 tokens, measured on V100 32\,GB GPUs. GPU-h: offline
training or datastore build. Serve: scoring time relative to a plain forward pass. Storage: added
bytes; for Full CPT, a new bf16 checkpoint. Bottom: compact pools from \cref{app:efficiency} using
one concatenated top-8 pass; $^*$times a two-pass streaming script, while a single-pass build takes
1.4\,GPU-h.}
\label{tab:cost}
\end{table}

\subsection{Compute Cost}
\label{sec:cost}

The build and scoring columns of \cref{tab:cost} expose different costs. Continued
pretraining pays for adaptation once. Gradient memory builds its store in a single pass but
looks up neighbors for each query. The full \method{} pool also reads each passage separately,
so repeated scoring soon costs more than training would have cost upfront.

The compact pool reads the selected passages in one pass and reuses layer-9 neighbors across
the other memory layers. Storing gradient signs keeps the index intact; by comparison,
subsampling based on loss or gradient norm does worse than keeping the same number of tokens
uniformly at random. The compact pool preserves the full pool's news gain within the
evaluation tolerance.

Prefill cost does not translate directly into decoding latency. Reading the model weights
dominates single-stream decode for the concatenated-passage pool, whose latency is close to
that of Qwen3-4B alone. The memory branch has a different bottleneck: moving a subsampled
store onto the GPU removes the cost of fetching gradient values from host memory. We report
the component ablations and separate prefill and decode measurements in \cref{app:efficiency}.

\begin{figure*}[t]
  \centering
  \includegraphics[width=\textwidth]{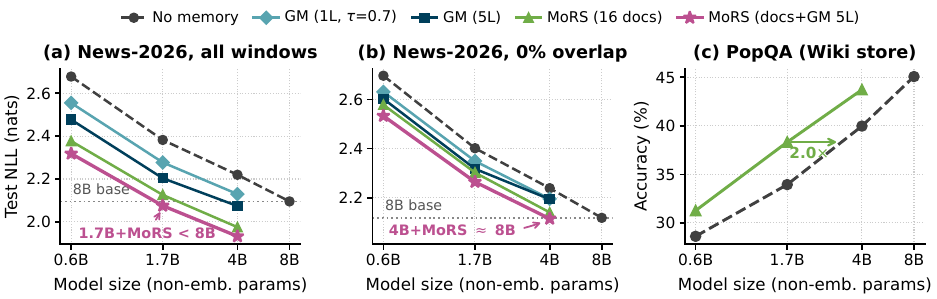}
  \caption{Memory versus model size in the Qwen3 family. \textbf{(a,b)}~News-2026 loss on all
  windows and on windows without verbatim overlap, using a 20M-token news store.
  \textbf{(c)}~PopQA accuracy with a Wikipedia store of the same size. The black curve shows each model without retrieval.}
  \label{fig:size}
\end{figure*}

\begin{figure*}[t]
\centering
\includegraphics[width=\linewidth]{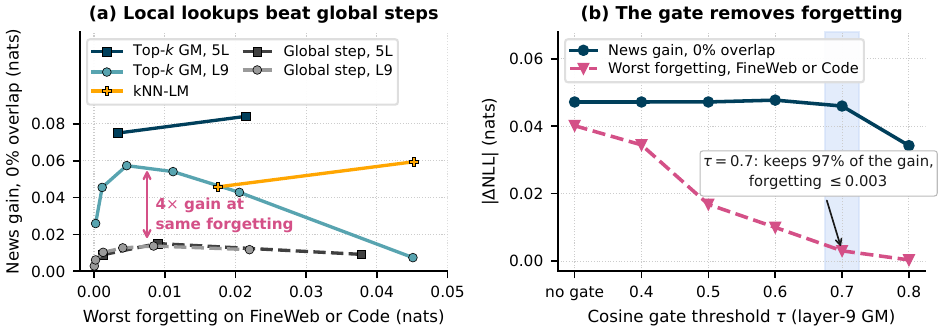}
\caption{Locality on zero-overlap News-2026 with Qwen3-1.7B. \textbf{(a)}~News loss reduction
against worst off-domain loss increase as step size varies. \textbf{(b)}~Effect of the cosine
threshold on news loss and forgetting at a fixed step size of $c=0.20$. The gate removes most of
the off-domain penalty before it starts to erode the news gain. See \cref{app:mech_sens}.}
\label{fig:review_summary}
\end{figure*}

\subsection{Memory and Model Size}
\label{sec:size}

The two news panels in \cref{fig:size} distinguish a smaller model's ability to reuse text
from its ability to generalize without verbatim overlap. With memory, Qwen3-1.7B beats the bare
8B model on the full news set, but not after overlapping windows are removed. Qwen3-4B with
memory remains on par with the 8B baseline even on the filtered set.

The PopQA panel illustrates a different use of memory: a Wikipedia store offsets more
parameters on factual questions than it does on average Wikipedia loss. Most tokens in an
article do not depend on recalling a particular fact, but the answer to a factual question
does. \Cref{app:size} gives the equivalent-size interpolation and shows that gradient memory
also adds to the passage gain on Qwen3-8B without the FineWeb penalty of concatenated passages.

\section{Mechanistic Analysis}
\label{sec:systems}

\subsection{H1: Depth and Locality}

On Wikipedia, using layer-9 keys at the output yields little benefit compared with writing
inside the network, where later layers can process the update. On news, tuned FFN-input
kNN-LM is competitive in-domain but raises FineWeb loss far more than gated gradient memory
does. \Cref{app:mech} examines write depth and step size separately.

In the matched-forgetting comparison in \cref{fig:review_summary}, averaging gradients over
the entire news store sacrifices much of the gain from retrieving updates for each token.
Local lookup alone does not ensure retention: output kNN-LM still mixes in its retrieved
distribution even when the match is weak. The cosine gate uses the gap in neighbor similarity
between news and off-domain text to skip such updates. In the layer-9 sweep, it preserves
97\% of the news gain and limits forgetting to 0.003 nats per token. Mixing with the base
model also limits the forgetting that comes from writing to more layers.

The code datastore is a counterexample to treating locality as a default. On held-out Python
files, local gradient memory is effectively tied with the base model, but a global step lowers
loss. This is consistent with updates to syntax and usage being useful across files rather than
only near particular examples.

\subsection{H2: Gradient Effective Rank}

The growth and projection curves in \cref{fig:newsscalerank} distinguish two kinds of
capacity. A larger news store supplies additional updates, but a projection onto the leading
gradient directions removes most of their benefit. The result does not follow from effective
rank: news has the lowest rank among the domains we measured. At the same projection dimension,
Wikipedia preserves most of its gain, as the cross-domain comparison in \cref{app:spectrum}
shows.

Effective rank measures where gradient energy lies, not which directions help the queries for
which they are retrieved. A shared shift to post-cutoff news can dominate the spectrum even if
smaller directions carry useful distinctions between entities and events.

\section{Safety and Capability Limits}

\subsection{Worst-Case Safety}
\label{sec:use}

When the datastore and test domain differ, appending retrieved text gives the model no way to
choose its original prediction instead. Even kNN-LM, which keeps the original prediction in
the pool, assigns the same interpolation weight to useful and irrelevant neighbors. To
isolate the role of weighting, the passage comparison in \cref{fig:equalflop} starts with the
same retriever and candidate passages. Static methods often raise loss, but the fixed-share
mixture stays at or below base loss in all nine domain--datastore pairs.

On off-domain text, the base branch gains weight when it predicts the observed tokens better
than the retrieval branches. Bayesian model averaging also keeps window-level loss close to
base, but can suppress a passage before it sees the part it was retrieved for. The fixed share
restores some prior mass at each step so that passage can compete again.
The retention result also persists as the Wikipedia and Code stores grow, as shown in
\cref{app:domain}.

\subsection{H3: Factual Recall versus Skills}
\label{sec:tasks}

\begin{table}[t]
\centering\small
\setlength{\tabcolsep}{4pt}
\begin{tabular}{@{}lrrrr@{}}
\toprule
& \multicolumn{2}{c}{Qwen3-1.7B} & \multicolumn{2}{c}{Qwen3-8B} \\
\cmidrule(lr){2-3}\cmidrule(lr){4-5}
Passages & Psg. & +\,GM 5L & Psg. & +\,GM 5L \\
\midrule
\TabGmWeakRetBody
\bottomrule
\end{tabular}
\caption{Ten-way accuracy in percent on News-2026 Event QA questions with a supporting article
in the datastore. Each row compares the same passage condition with and without five-layer
gradient memory.}
\label{tab:gmweakret}
\end{table}

On PopQA~\citep{mallen2023popqa}, the mixture and passages alone give similar gains.
News-2026 Event QA shows when gradient memory matters: adding it to strong passages barely
affects accuracy, but it helps at both model sizes when the supporting article is removed,
the evidence is truncated, or no passages are supplied. These ablations in \cref{tab:gmweakret}
show that the store is useful even when the passage retriever fails.

For questions backed by an article, the passage mixture also improves answer generation
over continued pretraining with replay. But on questions whose supporting text is absent,
the gain is smaller. \Cref{app:tasks} reports the split by coverage as well as the generation
results.

Commonsense accuracy and LAMBADA~\citep{paperno2016lambada} change little. A retrieved
worked solution helps the untuned base model on
GSM8K~\citep{cobbe2021gsm8k}. A random solution from the same datastore lowers accuracy,
so the improvement comes from finding a relevant demonstration rather than simply showing
the model the format of a solution. After fine-tuning on worked solutions, retrieval has
little effect. Nor does it consistently improve instruction following on
IFEval~\citep{zhou2023ifeval}. See \cref{app:post}.

In free generation, a document can make the question easier to predict without helping to
answer it. On GSM8K, irrelevant FineWeb passages draw weight away from the standalone branch,
and subsequent updates reinforce that choice using tokens the mixture generated itself.
Answer accuracy drops even though teacher-forced response loss remains close to that of the
standalone model. The observed-token guarantee does not constrain this decoding process.

\section{Conclusion}

The gradient-step view distinguishes where an update enters the network from which
inputs receive it. Intermediate writes help on Wikipedia. Local updates give a better
adaptation trade-off on post-cutoff news, but a global step works better on Python code.

Gradient memory complements weak passages. Mixing both with the standalone model
preserves most of the news gain of continued pretraining without its off-domain loss.
This makes new information available to a frozen model without teaching it a new skill.
The mixture can use observed tokens to judge its sources, but not to verify its own
generated answers.\label{endofcontent}

\clearpage
\section*{Limitations}

Our evaluation covers English corpora, models up to 8B parameters, and exact multi-layer search up
to 20M tokens, alongside 100M-token layer-9 Wikipedia and IVF-PQ64~\citep{jegou2011pq} benchmarks
in \cref{fig:scale100m}; scaling to larger backbones, multilingual text, and billion-token
multi-layer approximate stores is left to future work. On Python code in \cref{tab:gradmemcode},
global steps outperform local gradient memory, suggesting that kernel locality should be chosen per
domain. Because retrieval shifts adaptation compute from offline training to inference, extending
the compact pools, shared-layer lookup, and 1-bit quantization of \cref{sec:cost} and
\cref{app:efficiency} to GPU-resident search for larger models and higher query loads remains open.
The fixed-share regret bound holds only for teacher-forced scoring with observed targets and
tightens with window length, from roughly 0.042 nats per token at 64 tokens to \BoundPlain{} at
193; in open-ended generation, where \method{} updates on its own outputs in \cref{app:post},
maintaining that bound requires an external signal such as answer verification or held-out
calibration. We also leave updates that contradict pretrained facts and broader off-domain suites
beyond FineWeb and Python code for follow-up evaluation. We will release the evaluation code,
News-2026-09 token-id scripts, and table-rebuilding commands.

\section*{Ethics Statement}

We use only publicly released benchmarks, open-weight models, and open-source software for
non-commercial academic research, with full artifact details in \cref{app:repro}. Upstream licenses
are Apache-2.0 for ContinuousBench News-2026-09, Qwen3, MiniLM, IFEval, OpenBookQA, and WinoGrande;
CC BY-SA 3.0 and GFDL for Wikipedia; ODC-By for FineWeb-Edu and Tulu-3 SFT; MIT for MetaMathQA,
PopQA, GSM8K, LAMBADA, and FAISS; modified MIT for GPT-2; CC BY-SA 4.0 for ARC-Easy; CC BY-NC 3.0
for SciQ; and the respective source repository licenses for codeparrot-clean. This work involves no
human annotation or human-subject studies. To avoid redistributing copyrighted news text from
News-2026-09, we release only token-id indices, evaluation code, and table-rebuilding scripts under
the MIT license for research use. Public news, web, encyclopedia, and code corpora mention public
figures and may retain personally identifying information, bias, or offensive text from their
upstream releases; we do not redistribute raw text from any corpus, and we remove items sharing a
13-gram with GSM8K or IFEval from the post-training datastores.

Storing knowledge in an external datastore makes it straightforward to update or delete outdated
records without retraining~\citep{min2024silo}, since removing an entry deletes its passage
together with its keys and gradients across all layers. Because keys and gradients are computed
directly from stored tokens, a gradient datastore has the same sensitivity as the source text and
requires matching access controls. Write access to the datastore also allows steering model outputs
or injecting misinformation, and our regret bound constrains only teacher-forced NLL relative to
the base model, not generated claims; any deployment therefore needs datastore curation and output
verification to avoid surfacing false or biased passages. From an energy perspective, repeated
continued pretraining spends GPU compute on every corpus update, whereas a datastore indexes new
text in a single pass. Uncompressed per-token search raises per-query inference cost, which our
compact pools, shared-layer lookup, and 1-bit quantization cut substantially alongside storage.

\bibliography{refs}

@inproceedings{khandelwal2020knnlm,
  url = {https://arxiv.org/abs/1911.00172},
  title     = {Generalization through Memorization: Nearest Neighbor Language Models},
  author    = {Khandelwal, Urvashi and Levy, Omer and Jurafsky, Dan and Zettlemoyer, Luke and Lewis, Mike},
  booktitle = {Proceedings of ICLR},
  year      = {2020}
}

@inproceedings{borgeaud2022retro,
  url = {https://arxiv.org/abs/2112.04426},
  title     = {Improving Language Models by Retrieving from Trillions of Tokens},
  author    = {Borgeaud, Sebastian and Mensch, Arthur and Hoffmann, Jordan and Cai, Trevor and Rutherford, Eliza and Millican, Katie and van den Driessche, George and Lespiau, Jean-Baptiste and Damoc, Bogdan and Clark, Aidan and de Las Casas, Diego and Guy, Aurelia and Menick, Jacob and Ring, Roman and Hennigan, Tom and Huang, Saffron and Maggiore, Loren and Jones, Chris and Cassirer, Albin and Brock, Andy and Paganini, Michela and Irving, Geoffrey and Vinyals, Oriol and Osindero, Simon and Simonyan, Karen and Rae, Jack W. and Elsen, Erich and Sifre, Laurent},
  booktitle = {Proceedings of ICML},
  year      = {2022}
}

@article{ram2023incontext,
  url = {https://arxiv.org/abs/2302.00083},
  title   = {In-Context Retrieval-Augmented Language Models},
  author  = {Ram, Ori and Levine, Yoav and Dalmedigos, Itay and Muhlgay, Dor and Shashua, Amnon and Leyton-Brown, Kevin and Shoham, Yoav},
  journal = {Transactions of the Association for Computational Linguistics},
  volume  = {11},
  pages   = {1316--1331},
  year    = {2023}
}

@inproceedings{shi2024replug,
  url = {https://arxiv.org/abs/2301.12652},
  title     = {{REPLUG}: Retrieval-Augmented Black-Box Language Models},
  author    = {Shi, Weijia and Min, Sewon and Yasunaga, Michihiro and Seo, Minjoon and James, Richard and Lewis, Mike and Zettlemoyer, Luke and Yih, Wen-tau},
  booktitle = {Proceedings of NAACL},
  year      = {2024}
}

@inproceedings{shao2024massiveds,
  url = {https://arxiv.org/abs/2407.12854},
  title     = {Scaling Retrieval-Based Language Models with a Trillion-Token Datastore},
  author    = {Shao, Rulin and He, Jacqueline and Asai, Akari and Shi, Weijia and Dettmers, Tim and Min, Sewon and Zettlemoyer, Luke and Koh, Pang Wei},
  booktitle = {Advances in Neural Information Processing Systems},
  year      = {2024}
}

@inproceedings{min2024silo,
  url = {https://arxiv.org/abs/2308.04430},
  title     = {{SILO} Language Models: Isolating Legal Risk in a Nonparametric Datastore},
  author    = {Min, Sewon and Gururangan, Suchin and Wallace, Eric and Shi, Weijia and Hajishirzi, Hannaneh and Smith, Noah A. and Zettlemoyer, Luke},
  booktitle = {Proceedings of ICLR},
  year      = {2024}
}

@inproceedings{he2021efficient,
  url = {https://arxiv.org/abs/2109.04212},
  title     = {Efficient Nearest Neighbor Language Models},
  author    = {He, Junxian and Neubig, Graham and Berg-Kirkpatrick, Taylor},
  booktitle = {Proceedings of EMNLP},
  year      = {2021}
}

@inproceedings{drozdov2022neighbors,
  url = {https://arxiv.org/abs/2210.15859},
  title     = {You can't pick your neighbors, or can you? {When} and How to Rely on Retrieval in the {kNN-LM}},
  author    = {Drozdov, Andrew and Wang, Shufan and Rahimi, Razieh and McCallum, Andrew and Zamani, Hamed and Iyyer, Mohit},
  booktitle = {Findings of EMNLP},
  year      = {2022}
}

@inproceedings{xu2023why,
  url = {https://arxiv.org/abs/2301.02828},
  title     = {Why do Nearest Neighbor Language Models Work?},
  author    = {Xu, Frank F. and Alon, Uri and Neubig, Graham},
  booktitle = {Proceedings of ICML},
  year      = {2023}
}

@inproceedings{wang2023knnlmgen,
  url = {https://arxiv.org/abs/2305.14625},
  title     = {{kNN-LM} Does Not Improve Open-ended Text Generation},
  author    = {Wang, Shufan and Song, Yixiao and Drozdov, Andrew and Garimella, Aparna and Manjunatha, Varun and Iyyer, Mohit},
  booktitle = {Proceedings of EMNLP},
  year      = {2023}
}

@inproceedings{lewis2020rag,
  url = {https://arxiv.org/abs/2005.11401},
  title     = {Retrieval-Augmented Generation for Knowledge-Intensive {NLP} Tasks},
  author    = {Lewis, Patrick and Perez, Ethan and Piktus, Aleksandra and Petroni, Fabio and Karpukhin, Vladimir and Goyal, Naman and K{\"u}ttler, Heinrich and Lewis, Mike and Yih, Wen-tau and Rockt{\"a}schel, Tim and Riedel, Sebastian and Kiela, Douwe},
  booktitle = {Advances in Neural Information Processing Systems},
  year      = {2020}
}

@inproceedings{guu2020realm,
  url = {https://arxiv.org/abs/2002.08909},
  title     = {Retrieval Augmented Language Model Pre-Training},
  author    = {Guu, Kelvin and Lee, Kenton and Tung, Zora and Pasupat, Panupong and Chang, Ming-Wei},
  booktitle = {Proceedings of ICML},
  pages     = {3929--3938},
  year      = {2020}
}

@article{izacard2023atlas,
  url = {https://arxiv.org/abs/2208.03299},
  title   = {Atlas: Few-shot Learning with Retrieval Augmented Language Models},
  author  = {Izacard, Gautier and Lewis, Patrick and Lomeli, Maria and Hosseini, Lucas and Petroni, Fabio and Schick, Timo and Dwivedi-Yu, Jane and Joulin, Armand and Riedel, Sebastian and Grave, Edouard},
  journal = {Journal of Machine Learning Research},
  volume  = {24},
  number  = {251},
  pages   = {1--43},
  year    = {2023}
}

@article{kaplan2020scaling,
  url = {https://arxiv.org/abs/2001.08361},
  title   = {Scaling Laws for Neural Language Models},
  author  = {Kaplan, Jared and McCandlish, Sam and Henighan, Tom and Brown, Tom B. and Chess, Benjamin and Child, Rewon and Gray, Scott and Radford, Alec and Wu, Jeffrey and Amodei, Dario},
  journal = {arXiv preprint arXiv:2001.08361},
  year    = {2020}
}

@inproceedings{hoffmann2022chinchilla,
  url = {https://arxiv.org/abs/2203.15556},
  title     = {An Empirical Analysis of Compute-Optimal Large Language Model Training},
  author    = {Hoffmann, Jordan and Borgeaud, Sebastian and Mensch, Arthur and Buchatskaya, Elena and Cai, Trevor and Rutherford, Eliza and de Las Casas, Diego and Hendricks, Lisa Anne and Welbl, Johannes and Clark, Aidan and Hennigan, Tom and Noland, Eric and Millican, Katie and van den Driessche, George and Damoc, Bogdan and Guy, Aurelia and Osindero, Simon and Simonyan, Karen and Elsen, Erich and Vinyals, Oriol and Rae, Jack and Sifre, Laurent},
  booktitle = {Advances in Neural Information Processing Systems},
  year      = {2022}
}

@article{herbster1998tracking,
  doi = {10.1023/A:1007424614876},
  title   = {Tracking the Best Expert},
  author  = {Herbster, Mark and Warmuth, Manfred K.},
  journal = {Machine Learning},
  volume  = {32},
  number  = {2},
  pages   = {151--178},
  year    = {1998}
}

@article{hoeting1999bma,
  doi = {10.1214/ss/1009212519},
  title   = {Bayesian Model Averaging: A Tutorial},
  author  = {Hoeting, Jennifer A. and Madigan, David and Raftery, Adrian E. and Volinsky, Chris T.},
  journal = {Statistical Science},
  volume  = {14},
  number  = {4},
  pages   = {382--417},
  year    = {1999}
}

@article{jegou2011pq,
  doi = {10.1109/TPAMI.2010.57},
  title   = {Product Quantization for Nearest Neighbor Search},
  author  = {J{\'e}gou, Herv{\'e} and Douze, Matthijs and Schmid, Cordelia},
  journal = {IEEE Transactions on Pattern Analysis and Machine Intelligence},
  volume  = {33},
  number  = {1},
  pages   = {117--128},
  year    = {2011}
}

@article{johnson2019faiss,
  url = {https://arxiv.org/abs/1702.08734},
  title   = {Billion-scale Similarity Search with {GPUs}},
  author  = {Johnson, Jeff and Douze, Matthijs and J{\'e}gou, Herv{\'e}},
  journal = {IEEE Transactions on Big Data},
  volume  = {7},
  number  = {3},
  pages   = {535--547},
  year    = {2021}
}

@inproceedings{penedo2024fineweb,
  url = {https://arxiv.org/abs/2406.17557},
  title     = {The {FineWeb} Datasets: Decanting the Web for the Finest Text Data at Scale},
  author    = {Penedo, Guilherme and Kydl{\'\i}{\v{c}}ek, Hynek and Ben Allal, Loubna and Lozhkov, Anton and Mitchell, Margaret and Raffel, Colin and Von Werra, Leandro and Wolf, Thomas},
  booktitle = {Advances in Neural Information Processing Systems, Datasets and Benchmarks Track},
  year      = {2024}
}

@inproceedings{mallen2023popqa,
  url = {https://arxiv.org/abs/2212.10511},
  title     = {When Not to Trust Language Models: Investigating Effectiveness of Parametric and Non-Parametric Memories},
  author    = {Mallen, Alex and Asai, Akari and Zhong, Victor and Das, Rajarshi and Khashabi, Daniel and Hajishirzi, Hannaneh},
  booktitle = {Proceedings of ACL},
  year      = {2023}
}

@inproceedings{wang2020minilm,
  url = {https://arxiv.org/abs/2002.10957},
  title     = {{MiniLM}: Deep Self-Attention Distillation for Task-Agnostic Compression of Pre-Trained Transformers},
  author    = {Wang, Wenhui and Wei, Furu and Dong, Li and Bao, Hangbo and Yang, Nan and Zhou, Ming},
  booktitle = {Advances in Neural Information Processing Systems},
  year      = {2020}
}

@inproceedings{reimers2019sbert,
  url = {https://arxiv.org/abs/1908.10084},
  title     = {Sentence-{BERT}: Sentence Embeddings using Siamese {BERT}-Networks},
  author    = {Reimers, Nils and Gurevych, Iryna},
  booktitle = {Proceedings of EMNLP-IJCNLP},
  year      = {2019}
}

@inproceedings{broder1997minhash,
  doi = {10.1109/SEQUEN.1997.666900},
  title     = {On the Resemblance and Containment of Documents},
  author    = {Broder, Andrei Z.},
  booktitle = {Proceedings of Compression and Complexity of Sequences},
  year      = {1997}
}

@inproceedings{lee2022dedup,
  url = {https://arxiv.org/abs/2107.06499},
  title     = {Deduplicating Training Data Makes Language Models Better},
  author    = {Lee, Katherine and Ippolito, Daphne and Nystrom, Andrew and Zhang, Chiyuan and Eck, Douglas and Callison-Burch, Chris and Carlini, Nicholas},
  booktitle = {Proceedings of ACL},
  year      = {2022}
}

@inproceedings{wang2023shall,
  url = {https://arxiv.org/abs/2304.06762},
  title     = {Shall We Pretrain Autoregressive Language Models with Retrieval? {A} Comprehensive Study},
  author    = {Wang, Boxin and Ping, Wei and Xu, Peng and McAfee, Lawrence and Liu, Zihan and Shoeybi, Mohammad and Dong, Yi and Kuchaiev, Oleksii and Li, Bo and Xiao, Chaowei and Anandkumar, Anima and Catanzaro, Bryan},
  booktitle = {Proceedings of EMNLP},
  year      = {2023}
}

@techreport{radford2019gpt2,
  url = {https://cdn.openai.com/better-language-models/language_models_are_unsupervised_multitask_learners.pdf},
  title   = {Language Models are Unsupervised Multitask Learners},
  author  = {Radford, Alec and Wu, Jeffrey and Child, Rewon and Luan, David and Amodei, Dario and Sutskever, Ilya},
  institution = {OpenAI},
  year    = {2019}
}

@inproceedings{zheng2021adaptive,
  url = {https://arxiv.org/abs/2105.13022},
  title     = {Adaptive Nearest Neighbor Machine Translation},
  author    = {Zheng, Xin and Zhang, Zhirui and Guo, Junliang and Huang, Shujian and Chen, Boxing and Luo, Weihua and Chen, Jiajun},
  booktitle = {Proceedings of ACL-IJCNLP},
  year      = {2021}
}

@inproceedings{zellers2019hellaswag,
  title={{HellaSwag}: Can a Machine Really Finish Your Sentence?},
  author={Zellers, Rowan and Holtzman, Ari and Bisk, Yonatan and Farhadi, Ali and Choi, Yejin},
  booktitle={Proceedings of ACL},
  year={2019}
}

@inproceedings{bisk2020piqa,
  title={{PIQA}: Reasoning about Physical Commonsense in Natural Language},
  author={Bisk, Yonatan and Zellers, Rowan and Le Bras, Ronan and Gao, Jianfeng and Choi, Yejin},
  booktitle={Proceedings of AAAI},
  year={2020}
}

@inproceedings{sakaguchi2020winogrande,
  title={{WinoGrande}: An Adversarial {Winograd} Schema Challenge at Scale},
  author={Sakaguchi, Keisuke and Le Bras, Ronan and Bhagavatula, Chandra and Choi, Yejin},
  booktitle={Proceedings of AAAI},
  year={2020}
}

@article{clark2018arc,
  title={Think You Have Solved Question Answering? {Try} {ARC}, the {AI2} Reasoning Challenge},
  author={Clark, Peter and Cowhey, Isaac and Etzioni, Oren and Khot, Tushar and Sabharwal, Ashish and Schoenick, Carissa and Tafjord, Oyvind},
  journal={arXiv preprint arXiv:1803.05457},
  year={2018}
}

@inproceedings{mihaylov2018openbookqa,
  title={Can a Suit of Armor Conduct Electricity? {A} New Dataset for Open Book Question Answering},
  author={Mihaylov, Todor and Clark, Peter and Khot, Tushar and Sabharwal, Ashish},
  booktitle={Proceedings of EMNLP},
  year={2018}
}

@inproceedings{welbl2017sciq,
  title={Crowdsourcing Multiple Choice Science Questions},
  author={Welbl, Johannes and Liu, Nelson F. and Gardner, Matt},
  booktitle={Proceedings of the Workshop on Noisy User-generated Text},
  year={2017}
}

@inproceedings{paperno2016lambada,
  title={The {LAMBADA} Dataset: Word Prediction Requiring a Broad Discourse Context},
  author={Paperno, Denis and Kruszewski, Germ{\'a}n and Lazaridou, Angeliki and Pham, Ngoc Quan and Bernardi, Raffaella and Pezzelle, Sandro and Baroni, Marco and Boleda, Gemma and Fern{\'a}ndez, Raquel},
  booktitle={Proceedings of ACL},
  year={2016}
}

@misc{gao2024harness,
  title={A Framework for Few-Shot Language Model Evaluation},
  author={Gao, Leo and Tow, Jonathan and Abbasi, Baber and Biderman, Stella and Black, Sid and DiPofi, Anthony and Foster, Charles and Golding, Laurence and Hsu, Jeffrey and Le Noac'h, Alain and Li, Haonan and McDonell, Kyle and Muennighoff, Niklas and Ociepa, Chris and Phang, Jason and Reynolds, Laria and Schoelkopf, Hailey and Skowron, Aviya and Sutawika, Lintang and Tang, Eric and Thite, Anish and Wang, Ben and Wang, Kevin and Zou, Andy},
  howpublished={Zenodo, version 0.4.3},
  doi={10.5281/zenodo.12608602},
  url={https://zenodo.org/records/12608602},
  year={2024}
}

@article{singh2026memorize,
  title={To Memorize or to Retrieve: Scaling the Interaction Between Pretraining and Retrieval},
  author={Singh, Karan and Yu, Michael and Gangal, Varun and Tao, Zhuofu and Kumar, Sachin and Liu, Emmy and Feng, Steven Y.},
  journal={arXiv preprint arXiv:2604.00715},
  year={2026}
}

@article{chen2026berag,
  title={{BERAG}: {Bayesian} Ensemble Retrieval-Augmented Generation for Knowledge-based Visual Question Answering},
  author={Chen, Jinghong and Mei, Jingbiao and Yang, Guangyu and Byrne, Bill},
  journal={arXiv preprint arXiv:2604.22678},
  year={2026}
}

@inproceedings{geng2025shallow,
  title={Great Memory, Shallow Reasoning: Limits of $k${NN}-{LM}s},
  author={Geng, Shangyi and Zhao, Wenting and Rush, Alexander M.},
  booktitle={Proceedings of NAACL},
  year={2025}
}

@inproceedings{lin2024radit,
  title={{RA-DIT}: Retrieval-Augmented Dual Instruction Tuning},
  author={Lin, Xi Victoria and Chen, Xilun and Chen, Mingda and Shi, Weijia and Lomeli, Maria and James, Richard and Rodriguez, Pedro and Kahn, Jacob and Szilvasy, Gergely and Lewis, Mike and Zettlemoyer, Luke and Yih, Wen-tau},
  booktitle={Proceedings of ICLR},
  year={2024}
}

@article{qwen2025qwen3,
  title={{Qwen3} Technical Report},
  author={Yang, An and Li, Anfeng and Yang, Baosong and Zhang, Beichen and Hui, Binyuan and Zheng, Bo and Yu, Bowen and Gao, Chang and Huang, Chengen and Lv, Chenxu and Zheng, Chujie and Liu, Dayiheng and Zhou, Fan and Huang, Fei and Hu, Feng and Ge, Hao and Wei, Haoran and Lin, Huan and Tang, Jialong and Yang, Jian and Tu, Jianhong and Zhang, Jianwei and Yang, Jianxin and Yang, Jiaxi and Zhou, Jing and Zhou, Jingren and Lin, Junyang and Dang, Kai and Bao, Keqin and Yang, Kexin and Yu, Le and Deng, Lianghao and Li, Mei and Xue, Mingfeng and Li, Mingze and Zhang, Pei and Wang, Peng and Zhu, Qin and Men, Rui and Gao, Ruize and Liu, Shixuan and Luo, Shuang and Li, Tianhao and Tang, Tianyi and Yin, Wenbiao and Ren, Xingzhang and Wang, Xinyu and Zhang, Xinyu and Ren, Xuancheng and Fan, Yang and Su, Yang and Zhang, Yichang and Zhang, Yinger and Wan, Yu and Liu, Yuqiong and Wang, Zekun and Cui, Zeyu and Zhang, Zhenru and Zhou, Zhipeng and Qiu, Zihan},
  journal={arXiv preprint arXiv:2505.09388},
  year={2025}
}

@inproceedings{yu2024metamath,
  title={{MetaMath}: Bootstrap Your Own Mathematical Questions for Large Language Models},
  author={Yu, Longhui and Jiang, Weisen and Shi, Han and Yu, Jincheng and Liu, Zhengying and Zhang, Yu and Kwok, James T. and Li, Zhenguo and Weller, Adrian and Liu, Weiyang},
  booktitle={Proceedings of ICLR},
  year={2024}
}

@inproceedings{lambert2024tulu3,
  title={T{\"u}lu 3: Pushing Frontiers in Open Language Model Post-Training},
  author={Lambert, Nathan and Morrison, Jacob and Pyatkin, Valentina and Huang, Shengyi and Ivison, Hamish and Brahman, Faeze and Miranda, Lester James V. and Liu, Alisa and Dziri, Nouha and Lyu, Xinxi and Gu, Yuling and Malik, Saumya and Graf, Victoria and Hwang, Jena D. and Yang, Jiangjiang and Le Bras, Ronan and Tafjord, Oyvind and Wilhelm, Christopher and Soldaini, Luca and Smith, Noah A. and Wang, Yizhong and Dasigi, Pradeep and Hajishirzi, Hannaneh},
  booktitle={Proceedings of COLM},
  year={2025}
}

@article{cobbe2021gsm8k,
  title={Training Verifiers to Solve Math Word Problems},
  author={Cobbe, Karl and Kosaraju, Vineet and Bavarian, Mohammad and Chen, Mark and Jun, Heewoo and Kaiser, Lukasz and Plappert, Matthias and Tworek, Jerry and Hilton, Jacob and Nakano, Reiichiro and Hesse, Christopher and Schulman, John},
  journal={arXiv preprint arXiv:2110.14168},
  year={2021}
}

@article{zhou2023ifeval,
  title={Instruction-Following Evaluation for Large Language Models},
  author={Zhou, Jeffrey and Lu, Tianjian and Mishra, Swaroop and Brahma, Siddhartha and Basu, Sujoy and Luan, Yi and Zhou, Denny and Hou, Le},
  journal={arXiv preprint arXiv:2311.07911},
  year={2023}
}

@inproceedings{jacot2018ntk,
  title={Neural Tangent Kernel: Convergence and Generalization in Neural Networks},
  author={Jacot, Arthur and Gabriel, Franck and Hongler, Cl{\'e}ment},
  booktitle={Advances in Neural Information Processing Systems},
  year={2018}
}

@inproceedings{malladi2023kernel,
  title={A Kernel-Based View of Language Model Fine-Tuning},
  author={Malladi, Sadhika and Wettig, Alexander and Yu, Dingli and Chen, Danqi and Arora, Sanjeev},
  booktitle={Proceedings of ICML},
  year={2023}
}

@inproceedings{irie2022dual,
  title={The Dual Form of Neural Networks Revisited: Connecting Test Time Predictions to Training Patterns via Spotlights of Attention},
  author={Irie, Kazuki and Csord{\'a}s, R{\'o}bert and Schmidhuber, J{\"u}rgen},
  booktitle={Proceedings of ICML},
  year={2022}
}

@inproceedings{vonoswald2023transformers,
  title={Transformers Learn In-Context by Gradient Descent},
  author={von Oswald, Johannes and Niklasson, Eyvind and Randazzo, Ettore and Sacramento, Jo{\~a}o and Mordvintsev, Alexander and Zhmoginov, Andrey and Vladymyrov, Max},
  booktitle={Proceedings of ICML},
  year={2023}
}

@inproceedings{akyurek2023learning,
  title={What Learning Algorithm Is In-Context Learning? {Investigations} with Linear Models},
  author={Aky{\"u}rek, Ekin and Schuurmans, Dale and Andreas, Jacob and Ma, Tengyu and Zhou, Denny},
  booktitle={Proceedings of ICLR},
  year={2023}
}

@inproceedings{dai2023gpt,
  title={Why Can {GPT} Learn In-Context? {Language} Models Secretly Perform Gradient Descent as Meta-Optimizers},
  author={Dai, Damai and Sun, Yutao and Dong, Li and Hao, Yaru and Ma, Shuming and Sui, Zhifang and Wei, Furu},
  booktitle={Findings of ACL},
  year={2023}
}

@inproceedings{hardt2024ttt,
  title={Test-Time Training on Nearest Neighbors for Large Language Models},
  author={Hardt, Moritz and Sun, Yu},
  booktitle={Proceedings of ICLR},
  year={2024}
}

@inproceedings{krause2018dynamic,
  title={Dynamic Evaluation of Neural Sequence Models},
  author={Krause, Ben and Kahembwe, Emmanuel and Murray, Iain and Renals, Steve},
  booktitle={Proceedings of ICML},
  year={2018}
}

@inproceedings{wu2022memorizing,
  title={Memorizing Transformers},
  author={Wu, Yuhuai and Rabe, Markus N. and Hutchins, DeLesley and Szegedy, Christian},
  booktitle={Proceedings of ICLR},
  year={2022}
}

@inproceedings{geva2021ffn,
  title={Transformer Feed-Forward Layers Are Key-Value Memories},
  author={Geva, Mor and Schuster, Roei and Berant, Jonathan and Levy, Omer},
  booktitle={Proceedings of EMNLP},
  year={2021}
}

@article{aizerman1964potential,
  title={Theoretical Foundations of the Potential Function Method in Pattern Recognition Learning},
  author={Aizerman, M. A. and Braverman, E. M. and Rozonoer, L. I.},
  journal={Automation and Remote Control},
  volume={25},
  pages={821--837},
  year={1964}
}

@inproceedings{katharopoulos2020transformers,
  title={Transformers are {RNN}s: Fast Autoregressive Transformers with Linear Attention},
  author={Katharopoulos, Angelos and Vyas, Apoorv and Pappas, Nikolaos and Fleuret, Fran{\c{c}}ois},
  booktitle={Proceedings of ICML},
  year={2020}
}

@inproceedings{schlag2021linear,
  title={Linear Transformers Are Secretly Fast Weight Programmers},
  author={Schlag, Imanol and Irie, Kazuki and Schmidhuber, J{\"u}rgen},
  booktitle={Proceedings of ICML},
  year={2021}
}

@article{domingos2020every,
  title={Every Model Learned by Gradient Descent Is Approximately a Kernel Machine},
  author={Domingos, Pedro},
  journal={arXiv preprint arXiv:2012.00152},
  year={2020}
}

@inproceedings{meng2022rome,
  title={Locating and Editing Factual Associations in {GPT}},
  author={Meng, Kevin and Bau, David and Andonian, Alex and Belinkov, Yonatan},
  booktitle={Advances in Neural Information Processing Systems},
  year={2022}
}

@inproceedings{meng2023memit,
  title={Mass-Editing Memory in a Transformer},
  author={Meng, Kevin and Sharma, Arnab Sen and Andonian, Alex and Belinkov, Yonatan and Bau, David},
  booktitle={Proceedings of ICLR},
  year={2023}
}

@inproceedings{mitchell2022mend,
  title={Fast Model Editing at Scale},
  author={Mitchell, Eric and Lin, Charles and Bosselut, Antoine and Finn, Chelsea and Manning, Christopher D.},
  booktitle={Proceedings of ICLR},
  year={2022}
}

@inproceedings{hartvigsen2023grace,
  title={Aging with {GRACE}: Lifelong Model Editing with Discrete Key-Value Adaptors},
  author={Hartvigsen, Thomas and Sankaranarayanan, Swami and Palangi, Hamid and Kim, Yoon and Ghassemi, Marzyeh},
  booktitle={Advances in Neural Information Processing Systems},
  year={2023}
}

@inproceedings{hu2022lora,
  title={{LoRA}: Low-Rank Adaptation of Large Language Models},
  author={Hu, Edward J. and Shen, Yelong and Wallis, Phillip and Allen-Zhu, Zeyuan and Li, Yuanzhi and Wang, Shean and Wang, Lu and Chen, Weizhu},
  booktitle={Proceedings of ICLR},
  year={2022}
}

@inproceedings{lample2019large,
  title={Large Memory Layers with Product Keys},
  author={Lample, Guillaume and Sablayrolles, Alexandre and Ranzato, Marc'Aurelio and Denoyer, Ludovic and J{\'e}gou, Herv{\'e}},
  booktitle={Advances in Neural Information Processing Systems},
  year={2019}
}

@inproceedings{berges2024memory,
  title={Memory Layers at Scale},
  author={Berges, Vincent-Pierre and O{\u{g}}uz, Barlas and Haziza, Daniel and Yih, Wen-tau and Zettlemoyer, Luke and Ghosh, Gargi},
  booktitle={Proceedings of ICML},
  year={2025}
}

@inproceedings{roy2007effective,
  title={The Effective Rank: A Measure of Effective Dimensionality},
  author={Roy, Olivier and Vetterli, Martin},
  booktitle={Proceedings of EUSIPCO},
  year={2007}
}

@inproceedings{gao2023knnmt,
  title={Nearest Neighbor Machine Translation is Meta-Optimizer on Output Projection Layer},
  author={Gao, Ruize and Zhang, Zhirui and Du, Yichao and Liu, Lemao and Wang, Rui},
  booktitle={Proceedings of EMNLP},
  year={2023}
}

@inproceedings{su2026regrad,
  title={Retrievable Gradients: Continual Post-Training Without Cumulative Weight Drift},
  author={Su, Weihang and Kang, Jiacheng and Xu, Jingyan and Ai, Qingyao and Long, Jianming and Zhang, Hanwen and Du, Bangde and Cao, Xinyuan and Zhang, Min and Liu, Yiqun},
  booktitle={Proceedings of EMNLP},
  year={2026}
}

@inproceedings{su2025prag,
  title={Parametric Retrieval Augmented Generation},
  author={Su, Weihang and Tang, Yichen and Ai, Qingyao and Yan, Junxi and Wang, Changyue and Wang, Hongning and Ye, Ziyi and Zhou, Yujia and Liu, Yiqun},
  booktitle={Proceedings of SIGIR},
  year={2025}
}

@inproceedings{sprechmann2018mbpa,
  title={Memory-based Parameter Adaptation},
  author={Sprechmann, Pablo and Jayakumar, Siddhant M. and Rae, Jack W. and Pritzel, Alexander and Badia, Adri{\`a} Puigdom{\`e}nech and Uria, Benigno and Vinyals, Oriol and Hassabis, Demis and Pascanu, Razvan and Blundell, Charles},
  booktitle={Proceedings of ICLR},
  year={2018}
}

@inproceedings{wang2024wise,
  title={{WISE}: Rethinking the Knowledge Memory for Lifelong Model Editing of Large Language Models},
  author={Wang, Peng and Li, Zexi and Zhang, Ningyu and Xu, Ziwen and Yao, Yunzhi and Jiang, Yong and Xie, Pengjun and Huang, Fei and Chen, Huajun},
  booktitle={Advances in Neural Information Processing Systems},
  year={2024}
}

@inproceedings{cao2025memorydecoder,
  title={Memory Decoder: A Pretrained, Plug-and-Play Memory for Large Language Models},
  author={Cao, Jiaqi and Wang, Jiarui and Wei, Rubin and Guo, Qipeng and Chen, Kai and Zhou, Bowen and Lin, Zhouhan},
  booktitle={Advances in Neural Information Processing Systems},
  year={2025}
}

@inproceedings{yang2025synthetic,
  title={Synthetic Continued Pretraining},
  author={Yang, Zitong and Band, Neil and Li, Shuangping and Cand{\`e}s, Emmanuel and Hashimoto, Tatsunori},
  booktitle={Proceedings of ICLR},
  year={2025}
}

@inproceedings{eyuboglu2025cartridges,
  title={Cartridges: Lightweight and General-Purpose Long Context Representations via Self-Study},
  author={Eyuboglu, Sabri and Ehrlich, Ryan and Arora, Simran and Guha, Neel and Zinsley, Dylan and Liu, Emily and Rudra, Atri and Zou, James and Mirhoseini, Azalia and R{\'e}, Christopher},
  booktitle={Proceedings of ICLR},
  year={2026}
}

@inproceedings{liska2022streamingqa,
  title={{StreamingQA}: A Benchmark for Adaptation to New Knowledge over Time in Question Answering Models},
  author={Li{\v{s}}ka, Adam and Ko{\v{c}}isk{\'y}, Tom{\'a}{\v{s}} and Gribovskaya, Elena and Terzi, Tayfun and Sezener, Eren and Agrawal, Devang and de Masson d'Autume, Cyprien and Scholtes, Tim and Zaheer, Manzil and Young, Susannah and Gilsenan-McMahon, Ellen and Austin, Sophia and Blunsom, Phil and Lazaridou, Angeliki},
  booktitle={Proceedings of ICML},
  year={2022}
}

@inproceedings{jang2022temporalwiki,
  title={{TemporalWiki}: A Lifelong Benchmark for Training and Evaluating Ever-Evolving Language Models},
  author={Jang, Joel and Ye, Seonghyeon and Lee, Changho and Yang, Sohee and Shin, Joongbo and Han, Janghoon and Kim, Gyeonghun and Seo, Minjoon},
  booktitle={Proceedings of EMNLP},
  year={2022}
}

@inproceedings{jang2022ckl,
  title={Towards Continual Knowledge Learning of Language Models},
  author={Jang, Joel and Ye, Seonghyeon and Yang, Sohee and Shin, Joongbo and Han, Janghoon and Kim, Gyeonghun and Choi, Stanley Jungkyu and Seo, Minjoon},
  booktitle={Proceedings of ICLR},
  year={2022}
}

@inproceedings{ovadia2024finetuning,
  title={Fine-Tuning or Retrieval? {Comparing} Knowledge Injection in {LLMs}},
  author={Ovadia, Oded and Brief, Menachem and Mishaeli, Moshik and Elisha, Oren},
  booktitle={Proceedings of EMNLP},
  year={2024}
}

@article{kirkpatrick2017ewc,
  title={Overcoming Catastrophic Forgetting in Neural Networks},
  author={Kirkpatrick, James and Pascanu, Razvan and Rabinowitz, Neil and Veness, Joel and Desjardins, Guillaume and Rusu, Andrei A. and Milan, Kieran and Quan, John and Ramalho, Tiago and Grabska-Barwinska, Agnieszka and Hassabis, Demis and Clopath, Claudia and Kumaran, Dharshan and Hadsell, Raia},
  journal={Proceedings of the National Academy of Sciences},
  volume={114},
  number={13},
  pages={3521--3526},
  year={2017}
}

@incollection{mccloskey1989catastrophic,
  title={Catastrophic Interference in Connectionist Networks: The Sequential Learning Problem},
  author={McCloskey, Michael and Cohen, Neal J.},
  booktitle={Psychology of Learning and Motivation},
  volume={24},
  pages={109--165},
  publisher={Academic Press},
  year={1989}
}

@inproceedings{gururangan2020dont,
  title={Don't Stop Pretraining: Adapt Language Models to Domains and Tasks},
  author={Gururangan, Suchin and Marasovi{\'c}, Ana and Swayamdipta, Swabha and Lo, Kyle and Beltagy, Iz and Downey, Doug and Smith, Noah A.},
  booktitle={Proceedings of ACL},
  pages={8342--8360},
  year={2020}
}

@article{luo2023empirical,
  title={An Empirical Study of Catastrophic Forgetting in Large Language Models During Continual Fine-tuning},
  author={Luo, Yun and Yang, Zhen and Meng, Fandong and Li, Yafu and Zhou, Jie and Zhang, Yue},
  journal={IEEE Transactions on Audio, Speech and Language Processing},
  volume={33},
  pages={3776--3786},
  year={2025},
  url={https://doi.org/10.1109/TASLPRO.2025.3606231}
}

@article{ibrahim2024simple,
  title={Simple and Scalable Strategies to Continually Pre-train Large Language Models},
  author={Ibrahim, Adam and Th{\'e}rien, Benjamin and Gupta, Kshitij and Richter, Mats L. and Anthony, Quentin and Belilovsky, Eugene and Lesort, Timoth{\'e}e and Rish, Irina},
  journal={Transactions on Machine Learning Research},
  year={2024}
}

@inproceedings{koh2017influence,
  title={Understanding Black-box Predictions via Influence Functions},
  author={Koh, Pang Wei and Liang, Percy},
  booktitle={Proceedings of ICML},
  pages={1885--1894},
  year={2017}
}

@inproceedings{pruthi2020tracin,
  title={Estimating Training Data Influence by Tracing Gradient Descent},
  author={Pruthi, Garima and Liu, Frederick and Kale, Satyen and Sundararajan, Mukund},
  booktitle={Advances in Neural Information Processing Systems},
  year={2020}
}

@inproceedings{park2023trak,
  title={{TRAK}: Attributing Model Behavior at Scale},
  author={Park, Sung Min and Georgiev, Kristian and Ilyas, Andrew and Leclerc, Guillaume and Madry, Aleksander},
  booktitle={Proceedings of ICML},
  year={2023}
}

@inproceedings{xia2024less,
  title={{LESS}: Selecting Influential Data for Targeted Instruction Tuning},
  author={Xia, Mengzhou and Malladi, Sadhika and Gururangan, Suchin and Arora, Sanjeev and Chen, Danqi},
  booktitle={Proceedings of ICML},
  year={2024}
}

@article{liu2026continuousbench,
  title={{ContinuousBench}: Can Differentially Private Synthetic Text Improve Capabilities?},
  author={Liu, Peihan and Rosenblatt, Lucas and Kong, Weiwei and Ponomareva, Natalia and Kamath, Gautam and Cummings, Rachel and Geambasu, Roxana and Gan, Yu and Tsai, Lillian and Bie, Alex},
  journal={arXiv preprint arXiv:2606.01849},
  year={2026}
}

@book{tunstall2022natural,
  title={Natural Language Processing with Transformers: Building Language Applications with Hugging Face},
  author={Tunstall, Lewis and von Werra, Leandro and Wolf, Thomas},
  publisher={O'Reilly Media},
  year={2022}
}

@article{robertson2009bm25,
  title   = {The Probabilistic Relevance Framework: {BM25} and Beyond},
  author  = {Robertson, Stephen and Zaragoza, Hugo},
  journal = {Foundations and Trends in Information Retrieval},
  volume  = {3},
  number  = {4},
  pages   = {333--389},
  year    = {2009}
}

@inproceedings{paszke2019pytorch,
  url       = {https://arxiv.org/abs/1912.01703},
  title     = {{PyTorch}: An Imperative Style, High-Performance Deep Learning Library},
  author    = {Paszke, Adam and Gross, Sam and Massa, Francisco and Lerer, Adam and Bradbury, James and Chanan, Gregory and Killeen, Trevor and Lin, Zeming and Gimelshein, Natalia and Antiga, Luca and Desmaison, Alban and K{\"o}pf, Andreas and Yang, Edward and DeVito, Zach and Raison, Martin and Tejani, Alykhan and Chilamkurthy, Sasank and Steiner, Benoit and Fang, Lu and Bai, Junjie and Chintala, Soumith},
  booktitle = {Advances in Neural Information Processing Systems},
  year      = {2019}
}

@inproceedings{wolf2020transformers,
  url       = {https://aclanthology.org/2020.emnlp-demos.6/},
  title     = {Transformers: State-of-the-Art Natural Language Processing},
  author    = {Wolf, Thomas and Debut, Lysandre and Sanh, Victor and Chaumond, Julien and Delangue, Clement and Moi, Anthony and Cistac, Pierric and Rault, Tim and Louf, Remi and Funtowicz, Morgan and Davison, Joe and Shleifer, Sam and von Platen, Patrick and Ma, Clara and Jernite, Yacine and Plu, Julien and Xu, Canwen and Le Scao, Teven and Gugger, Sylvain and Drame, Mariama and Lhoest, Quentin and Rush, Alexander},
  booktitle = {Proceedings of the 2020 Conference on Empirical Methods in Natural Language Processing: System Demonstrations},
  pages     = {38--45},
  year      = {2020}
}

@inproceedings{lhoest2021datasets,
  url       = {https://aclanthology.org/2021.emnlp-demo.21/},
  title     = {Datasets: A Community Library for Natural Language Processing},
  author    = {Lhoest, Quentin and Villanova del Moral, Albert and Jernite, Yacine and Thakur, Abhishek and von Platen, Patrick and Patil, Suraj and Chaumond, Julien and Drame, Mariama and Plu, Julien and Tunstall, Lewis and Davison, Joe and {\v{S}}a{\v{s}}ko, Mario and Chhablani, Gunjan and Malik, Bhavitvya and Brandeis, Simon and Le Scao, Teven and Sanh, Victor and Xu, Canwen and Patry, Nicolas and McMillan-Major, Angelina and Schmid, Philipp and Gugger, Sylvain and Delangue, Cl{\'e}ment and Matussi{\`e}re, Th{\'e}o and Debut, Lysandre and Bekman, Stas and Cistac, Pierric and Goehringer, Thibault and Mustar, Victor and Lagunas, Fran{\c{c}}ois and Rush, Alexander and Wolf, Thomas},
  booktitle = {Proceedings of the 2021 Conference on Empirical Methods in Natural Language Processing: System Demonstrations},
  pages     = {175--184},
  year      = {2021}
}

\clearpage
\appendix
\raggedbottom
\section{Regret Bound Proof}
\label{app:proof}

This section states and proves the fixed-share regret bound of \method{} introduced in
\cref{sec:method}.
Suppose that after reading a full window, an oracle selects the best strategy for each token and
switches strategies $m$ times. Regret measures the excess loss of \method{}, which updates weights
online from past tokens alone, relative to this oracle. The bound decomposes into
$\log(1/\pi(h_1))$ to identify the initial strategy, $\log(1/(\alpha\pi(h')))$ per switch, and
$\log(1/(1-\alpha))\approx\alpha$ per token to maintain the switching share $\alpha$. Setting
$m=0$ with the base model as the oracle gives the \BoundPlain{}-nat bound of \cref{sec:method}:
$(\log 8+192\log(1/0.99))/193\approx 0.011+0.010$ nats per token on a 193-token window. The
inequality holds for every sequence without distributional assumptions.

Formally, let $L_{\mathrm{mix}}=-\sum_{t=1}^{T}\log p(x_t\mid x_{<t})$ be the mixture's loss
on a text of $T$ scored tokens and $L_{h_{1:T}}=-\sum_t\log p_{h_t}(x_t\mid x_{<t})$ the loss of any
sequence of strategies with $m$ switches.
\begin{proposition}\label{prop:bound}
For every text and every such sequence,
\begin{align*}
L_{\mathrm{mix}} \le L_{h_{1:T}} &+ \log\frac{1}{\pi(h_1)} + \sum_{j=1}^{m}\log\frac{1}{\alpha\,\pi(h'_j)}\\
  &+ (T-1-m)\log\frac{1}{1-\alpha},
\end{align*}
where $h'_j$ is the strategy entered at the $j$-th switch.
\end{proposition}

\begin{proof}
Write $P_t=\prod_{s<t}p(x_s\mid x_{<s})$ for the mixture's probability of the first $t-1$ scored tokens
and $V_t(h)=w_t(h)\,P_t$, so $V_1=\pi$. The update gives
\begin{align*}
V_{t+1}(h) = {}&(1-\alpha)\,V_t(h)\,p_h(x_t\mid x_{<t})\\ &+ \alpha\,\pi(h)\,P_{t+1},
\end{align*}
where, writing $p_h^{(t)}=p_h(x_t\mid x_{<t})$, for every strategy $g$
\begin{equation*}
P_{t+1}=\sum_{h}V_t(h)\,p_h^{(t)}\;\ge\; V_t(g)\,p_g^{(t)}.
\end{equation*}
The update therefore gives
\begin{align*}
V_{t+1}(h) &\ge (1-\alpha)\,V_t(h)\,p_h^{(t)} && \text{(stay at $h$)},\\
V_{t+1}(h') &\ge \alpha\,\pi(h')\,V_t(h)\,p_h^{(t)} && \text{(switch to $h'$)}.
\end{align*}
Chaining these along $h_{1:T}$ from $V_1(h_1)=\pi(h_1)$, and using
$P_{T+1}\ge V_T(h_T)\,p_{h_T}^{(T)}$, gives
\begin{equation*}
P_{T+1}\ge\pi(h_1)\,(1-\alpha)^{T-1-m}\prod_{j=1}^{m}\alpha\,\pi(h'_j)\prod_{t=1}^{T}p_{h_t}^{(t)}.
\end{equation*}
Taking $-\log$ of both sides proves the claim. Positions outside the scored span leave the
weights unchanged, so $T$ counts scored tokens only.
\end{proof}

\section{\method{} Design Details and Source Comparisons}
\label{app:mors}

This section details the \method{} prior and update rule, compares \method{} with related
retrieval and ensembling architectures, and evaluates alternative memory sources and retrievers
inside the mixture.

\subsection{Prior, Update Step, and Comparison with Related Methods}

\paragraph{Strategies and Prior.} \method{} mixes the frozen base model $p_{\mathrm{LM}}$ with
retrieved strategies without per-domain retuning. On Qwen3-1.7B and GPT-2 Large, the prior splits
probability mass equally among the active families: $1/3$ on the base model, $1/3$ across the 16
retrieved documents, and $1/3$ on gradient memory, or $1/2$ each when only passages are included.
Weights reset to the prior at the start of every evaluation window. On News-2026, sweeping
$\pi(\mathrm{LM}) \in [0.05, 0.75]$ shifts news loss by at most 0.015 nats while keeping FineWeb
at or below 2.386, so the compact pools in \cref{app:efficiency} assign the base model prior $1/2$.

\paragraph{Per-Token Update.} At token $t$, each strategy first outputs a next-token distribution:
each document strategy reads its retrieved passage in context, and gradient memory injects its
retrieved update at the target layers. Next, \method{} predicts the weighted mixture under the
current weights. Once $x_t$ is observed, each weight is multiplied by $p_h(x_t\mid x_{<t})$ and
renormalized, and a share $\alpha=0.01$ of the prior is mixed back in. Multiplicative updating alone yields Bayesian model averaging with $\alpha=0$, which commits to a
single strategy within a few dozen tokens; adding the fixed share keeps every weight above $\alpha\pi(h)$ so a strategy that
becomes relevant later in the window recovers within a few tokens~\citep{herbster1998tracking}.

\paragraph{Relation to other mixtures.} Unlike fixed kNN-LM interpolation, \method{} can
change the weight on retrieval within a window. Unlike concatenated RAG, it can also reduce the
weight of one passage without changing the others. The strategies share a frozen base model
and are weighted by observed predictions rather than by a trained router. The regret guarantee
for this update is derived in \cref{app:proof}.

\subsection{Gradient Memory versus kNN-LM inside \method{}}

\Cref{tab:knnmors} replaces gradient memory with kNN-LM inside the \method{} pool on News-2026
with Qwen3-1.7B and the 20M-token datastore. The kNN-LM variants use cosine keys from either the
final hidden state or the last FFN input with $k=1024$, tuning $\lambda$ on the news tuning half
separately for standalone use and inside each pool. Alone, both kNN-LM variants cause large
off-domain forgetting. Inside \method{}, their forgetting nearly disappears, though on zero-overlap
windows they add only \KcMorsDocsKnnFinalAdd{}--\KcMorsDocsKnnFfnAdd{} nats on top of the 16
passages, compared with \KcMorsDocsGmAdd{} for GM 5L. On all windows, where some spans appear
verbatim in the datastore, kNN-LM copies exact continuations well, and combining both memories
gives the lowest NLL on both news columns. In short, kNN-LM helps most on copied spans whereas
gradient memory transfers better to unseen text. The gated rows apply a top-1 cosine-distance
threshold tuned jointly with $\lambda$ on the news tuning half; inside \method{}, the tuning search
selects no gate because online reweighting already suppresses kNN-LM off-domain.

\begin{table}[t]
\centering
\scriptsize
\setlength{\tabcolsep}{2.5pt}
\begin{tabular}{@{}lrrrr@{}}
\toprule
& \multicolumn{2}{c}{News NLL} & \multicolumn{2}{c}{$\Delta$ vs.\ base} \\
\cmidrule(lr){2-3}\cmidrule(lr){4-5}
Method & All & Zero-ov. & FineWeb & Code \\
\midrule
\TabKnnMorsBody
\bottomrule
\end{tabular}
\caption{Gradient memory versus kNN-LM as the memory source inside \method{} on Qwen3-1.7B with the
20M-token News-2026 datastore across 256 test windows, 181 of which have zero overlap. The base row
reports absolute FineWeb and Code NLL. Passage rows use 16 MiniLM passages.}
\label{tab:knnmors}
\end{table}

\subsection{Passage Complementarity and Retriever Choice}

In the lowest passage-gain tercile of \cref{fig:gmcomplement}, gradient memory alone saves
\CompWeakGm{} nats against \CompWeakDocs{} for passages. Even in the highest tercile, adding it
saves another \CompStrongAdd{} nats.

\paragraph{Retriever robustness.} We replace the dense MiniLM retriever with token-level
Okapi BM25 on the same news store. The retrievers share 28\% of their top-16 passages on
news and at most 5\% on FineWeb and Code. On all news windows, the BM25 mixture scores
\RetrBmMorsNews{} nats, slightly ahead of \RetrMiniMorsNews{} for MiniLM; using both gives
\RetrBothMorsNews{}. Raw concatenation raises FineWeb loss with either retriever, but the
mixture stays within 0.001 nats of base loss on FineWeb and Code. These runs use the
no-BOS scoring protocol described in \cref{app:size}.

\section{Extended News-2026 Baselines and Architecture Replication}
\label{app:news_baselines}

This section reports full News-2026 component ablations and hyperparameter sweeps complementing
\cref{tab:news2026}, together with a cross-architecture replication on GPT-2 Large.

\subsection{Component Ablations and Continued-Pretraining Sweep}

\Cref{tab:news_controls} puts two adaptation choices on the same loss scale. The top panel
varies which frozen strategy can supply an update. The lower panel varies the strength of the
weight update: a higher learning rate reduces zero-overlap loss at the cost of more forgetting,
and training for three epochs loses ground on zero-overlap news despite lower loss on the full set.
The standard deviation of zero-overlap loss across baseline training runs is at most 0.001 nats.

\begin{table*}[t]
\centering\footnotesize
\setlength{\tabcolsep}{6pt}
\begin{tabular}{@{}lrrrr@{}}
\toprule
Method or setting & News (all) $\downarrow$ & News (zero-ov.) $\downarrow$ & FineWeb $\downarrow$ & Code $\downarrow$ \\
\midrule
\multicolumn{5}{@{}l}{\emph{A. Frozen-model ablations and global steps}} \\
\TabNewsAblationsBody
\midrule
\multicolumn{5}{@{}l}{\emph{B. Continued pretraining and replay}} \\
\TabNewsCptReplayBody
\bottomrule
\end{tabular}
\caption{News-2026 adaptation controls on Qwen3-1.7B with a 20M-token datastore. Loss is in nats
per token. A global step averages gradients over the entire store. Ungated gradient memory uses
its tuned step size rather than the fixed step size of the gate sweep in \cref{fig:review_summary}.}
\label{tab:news_controls}
\end{table*}

\subsection{Test-Time Training and Document-Level Gradient Banks}

\paragraph{Test-time training on neighbors.} We sweep SGD and AdamW updates to the layer-9
attention output projection, all-layer rank-16 LoRA, and full weights, tuning learning rates
on the news tuning split. The best zero-overlap run uses one full-weight AdamW update, gives
\BestTttClean{} nats, and takes \BestTttMs{} ms per query. It trails gated gradient memory
on news despite doing a backward pass for each query.

\paragraph{Document- versus Token-Level Gradient Memory.}
To compare document-level and token-level gradient storage at a fixed gradient source, we evaluate
a ReGrad-style document gradient bank~\citep{su2026regrad} on the frozen Qwen3-1.7B model over the
same \GradBankNDocs{} article-bounded 512-token chunks drawn from 29,040 News-2026 articles, taking
each chunk's 256-token passage at layer 9 and the five-layer set $\{2,9,16,23,27\}$. For each window,
the 64-token prefix retrieves the top-$K$ MiniLM passages with $K\in\{1,4,16\}$, sums their
precomputed per-chunk gradients $S_K = \sum_{d<K}\sum_{t\in d} b_t a_t^\top$, and adds
$\Delta\mathrm{out}_\ell(a) = -(c\,\mathrm{rms\_out}_\ell / r_{\ell,K})\, S_K a$ across the window,
with global median scale $r_{\ell,K}$ and step size $c\in[0.02,1.0]$ selected on the news tuning
half. We also evaluate per-window RMS normalization, a rank-16 random orthonormal input projection
denoted LoRA-16, and fixed-share \method{} mixing with the base model. Because we omit ReGrad's
meta-learning stage, this comparison isolates retrieval granularity for a fixed gradient source.

\Cref{tab:gradbank} shows that token-level gradient memory beats document-level banks at matched or
smaller storage. At 5.1\,GB exact-key storage, a 10\%-uniform int8 token store reaches 2.369 versus
2.390 for 6.4\,GB $K{=}16$ LoRA-16. Full exact-key 1-bit layer-9 gradient memory reaches 2.348
using 15.4\,GB exact or 6.4\,GB analytical PQ64 storage, which is $4.5\times$ the zero-overlap
reduction of LoRA-16 at $-0.054$ versus $-0.012$ nats. Even a 10\%-subsampled 1-bit token store at
1.5\,GB exact or 0.64\,GB analytical PQ64 reaches 2.375, ahead of both a 401\,GB full-rank layer-9
bank at 2.388 and a 2.00\,TB full-rank five-layer bank at 2.378. Summing all 255 token outer
products per chunk replaces the local top-$k$ token kernel with a linear sum over $255K$ tokens,
approaching the global gradient step in \cref{tab:news_controls} at 2.392 for layer 9 and 2.387 for
five layers.

\begin{table*}[t]
\centering\footnotesize
\setlength{\tabcolsep}{5pt}
\begin{tabular}{@{}lrrrrrr@{}}
\toprule
& \multicolumn{2}{c}{Storage} & \multicolumn{4}{c}{Test NLL} \\
\cmidrule(lr){2-3}\cmidrule(lr){4-7}
Method (Qwen3-1.7B, 20M News-2026) & Full & Compact & News (all) $\downarrow$ & News (zero-ov.) $\downarrow$ & FineWeb $\downarrow$ & Code $\downarrow$ \\
\midrule
\TabGradBankBody
\bottomrule
\end{tabular}
\caption{Document-level ReGrad-style gradient bank~\citep{su2026regrad} without meta-learning versus
token-level gradient memory on Qwen3-1.7B over the 20M-token News-2026 datastore, reporting test NLL
in nats across \GradBankNDocs{} article-bounded 512-token chunks from 29,040 source articles, each
read as a 256-token passage. Storage reports uncompressed fp16 bytes under Full and reduced bytes
under Compact: for LoRA-16, Full stores both $A$ and $B$ while Compact shares a fixed $A$ and stores
$B$ only, each plus the 117\,MB MiniLM index; full-rank stores fp16 $\Delta W_d \in
\mathbb{R}^{2048\times 2048}$ per chunk with no compact variant. For token-level gradient memory,
Full uses exact fp16 keys and Compact uses analytical IVF-PQ64 keys at 64\,B per key, with all NLLs
scored using exact keys and $\tau{=}0.7$.}
\label{tab:gradbank}
\end{table*}

\subsection{Cross-Architecture Replication on GPT-2 Large}
\label{app:gpt2}

\Cref{tab:gpt2rep} replicates the News-2026 evaluation on GPT-2 Large, where the base model scores
2.678 overall, 2.702 on zero-overlap windows, 2.809 on FineWeb, and 2.519 on Code. Five-layer
gradient memory reaches 2.586 zero-overlap and 2.813 on FineWeb, giving $3.4\times$ the gain of a
five-layer global step at 2.668 with almost no FineWeb shift. Tuned output kNN-LM reaches 2.561 on
zero-overlap news while pushing FineWeb up to 2.914 and Code to 2.755. Full \method{} with passages
and five-layer GM reaches 2.543 zero-overlap and lowers both FineWeb to \textbf{2.776} and Code to
2.441, ahead of kNN-LM in-domain and ahead of Full CPT at 2.854 FineWeb on retention. Five-layer GM
alone provides $2.3\times$ the zero-overlap gain of 16 retrieved passages on GPT-2 Large, $-0.116$
versus $-0.050$ nats, because GPT-2 Large uses in-context passages less effectively than
Qwen3-1.7B. Full CPT at 2.398 and LoRA CPT at 2.479 keep a larger in-domain edge here given the
wider shift between 2019 WebText and 2026 news.

\begin{table}[tb]
\centering\scriptsize
\setlength{\tabcolsep}{2.5pt}
\begin{tabular}{@{}lrrrr@{}}
\toprule
Method (GPT-2 Large, 20M News) & All $\downarrow$ & Zero-ov.\ $\downarrow$ & FW $\downarrow$ & Code $\downarrow$ \\
\midrule
\TabGpt2ReplicationBody
\bottomrule
\end{tabular}
\caption{Cross-architecture replication on the 774M-parameter 2019 GPT-2 Large model with the
20M-token News-2026 datastore: test NLL in nats over 256 test windows and 182 zero-overlap windows,
using LoRA $r=16$ and kNN-LM $\lambda=0.25$. Bold indicates the best score per column.}
\label{tab:gpt2rep}
\end{table}

\section{Serving Efficiency, Storage Compression, and 100M-Token Scaling}
\label{app:efficiency}

This section documents the timing protocol for \cref{tab:cost}, evaluates three compression and
serving reductions on Qwen3-1.7B News-2026 over the same 256 test windows and V100 hardware,
separates prefill from autoregressive decode latency, and measures scaling up to 100M stored
tokens.

\subsection{Timing Protocol and Approximate Key Search}

\paragraph{Measurement Protocol for \cref{tab:cost}.} All timings are wall-clock durations on
32\,GB V100 GPUs multiplied by the number of GPUs, excluding evaluation. Full CPT runs 76 steps of
$128\times 2048$ tokens on two GPUs with FSDP, and LoRA CPT runs on one GPU with activation
checkpointing. Gradient-memory builds time one forward--backward pass over the 20M tokens with fp16
keys and int8 values copied to host memory, using a ring buffer for the five-layer build so its
256\,GB of values need not reside in RAM. Serving cost is the GPU time to score the 512 News-2026
validation windows at batch size 8 divided by a plain forward pass under the same scoring harness.
Gradient memory runs as a single-pass forward hook that projects the layer input, runs exact top-64
cosine search over the 20M GPU-resident keys, gathers int8 values from host memory, and injects the
gated update; the five-layer hook repeats this lookup at all five layers. Document strategies
include MiniLM query encoding, passage search, and 16 passage-conditioned forward passes, and full
\method{} combines them with the five-layer hook. Build durations reproduce the original runs
within 1\%, at 4,756\,s versus 4,722\,s for layer-9 GM and 1,899\,s versus 1,898\,s for kNN-LM. The
break-even point divides the build-time saving over Full CPT by the extra serving time per scored
token.

\paragraph{Approximate Search with IVF-PQ.} On a single 32\,GB GPU, exact top-64 search over the 20M
256-dimensional fp16 layer-9 keys takes 1.15\,ms per query position. Compressing keys with
FAISS~\citep{johnson2019faiss} IVF-PQ using 4,096 lists and 32 subspaces reduces index size to
640\,MB and lowers search latency to 0.22\,ms at 8 probes with 48.8\% recall@32, and to 0.47\,ms at
32 probes with 51.3\% recall@32.

\subsection{Compact \method{} Pools and Similarity Gating}

Scoring 16 passages in 16 separate forward passes requires \CostMorsDocsX{}$\times$ base prefill,
matching the equal-FLOP budget of REPLUG and BMA in our main tables. In \cref{tab:eff_pareto}, a
compact two-branch \method{} pool mixes the frozen base model with a single concatenated pass over
the top-$k$ MiniLM passages. Bare concatenated RAG raises FineWeb to 2.410--2.417 and Code to
1.173--1.183, whereas online mixing with the base model holds FineWeb at 2.384 and Code at
1.155--1.156. Two-branch \method{} with concat-8 reaches \EffConcatEightClean{} on zero-overlap
news at \EffConcatEightX{}$\times$ prefill, improving on 16-passage \method{} at 2.302 with nearly
$3\times$ lower prefill, and concat-4 reaches 2.312 at \EffConcatFourX{}$\times$, ahead of LoRA CPT
at 2.327. Gating the retrieved branch on top-1 MiniLM cosine similarity via a News tuning-half
quantile $q \in \{0.05, 0.10\}$ keeps FineWeb and Code at exact base NLL while lowering off-domain
prefill to \EffConcatFourGateFwX{}--1.65$\times$ on FineWeb at under 8\% activation and
\EffConcatFourGateCodeX{}$\times$ on Code at 0\% activation. Because both this MiniLM gate and the
layer-9 cosine gate depend only on input representations, they also apply during free generation.

\begin{table*}[t]
\centering\footnotesize
\setlength{\tabcolsep}{4pt}
\begin{tabular}{@{}lrrrrrrrr@{}}
\toprule
& \multicolumn{4}{c}{Test NLL} & \multicolumn{2}{c}{Prefill} & \multicolumn{2}{c}{Storage} \\
\cmidrule(lr){2-5}\cmidrule(lr){6-7}\cmidrule(lr){8-9}
Method & All $\downarrow$ & Zero-ov.$\downarrow$ & FW $\downarrow$ & Code $\downarrow$ & News & FW & fp16 & PQ64 \\
\midrule
\TabEffParetoBody
\bottomrule
\end{tabular}
\caption{Serving and storage Pareto frontier on Qwen3-1.7B News-2026, reporting test NLL in nats.
Compact variants apply the same fixed-share rule with $\alpha=0.01$ as 16-passage \method{},
replacing 16 separate passage passes with one concatenated top-$k$ branch. Prefill reports measured
News and FineWeb cost relative to a plain forward pass; for MiniLM-gated \method{}, Code prefill is
1.01$\times$ at 0\% activation. Three-branch \method{} uses prior $[0.5, 0.25, 0.25]$; Prefill sums
measured branch costs, and Storage lists measured exact fp16 keys plus quantized values and the
117\,MB passage store under fp16 alongside analytical IVF-PQ64 key storage at 64\,B/key under PQ64,
with all NLLs scored using exact keys. $^\dagger$Measured with 1-bit values in all five layers and
one shared layer-9 key index from \cref{tab:eff_gm}; int8 values require 215\,GB and score
\EffThreeIntEightClean{} zero-overlap.}
\label{tab:eff_pareto}
\end{table*}

\subsection{Gradient-Memory Quantization, Subsampling, and Shared Lookup}

\paragraph{1-Bit Quantization vs.\ Token Dropping.} \Cref{tab:eff_gm} compares value
quantization and token subsampling for shrinking the 51.2\,GB layer-9 gradient store. Low-bit
quantization retains almost all accuracy. Int4 at 2.346 and int2 at \EffIntTwoClean{} match int8 at
\EffIntEightClean{}, while 1-bit sign quantization with one fp16 scale per vector shrinks values
$8\times$ to 5.16\,GB for 20M tokens at a cost of only $+0.002$ nats standalone, reaching
\EffSignOneClean{}, and $0.000$ nats inside three-branch \method{} at 2.273. Total layer-9 storage
drops from 51.2\,GB to \EffSignOneFpGB{}\,GB with fp16 keys or \EffSignOnePqGB{}\,GB with IVF-PQ64
keys, fitting on a single GPU. Surprise-based token dropping performs worse than uniform random
subsampling. Keeping 10\% of tokens uniformly reaches \EffRandTenClean{}, whereas keeping the top
10\% by gradient norm or cross-entropy loss degrades to \EffGnormTenClean{} and
\EffLossTenClean{}, because extreme-loss filtering shifts the stored key distribution away from
typical query states and retains high-variance outliers.

\paragraph{Shared Layer-9 Lookup and Entropy Skipping.} Running independent exact searches at five
layers costs \CostGmFiveX{}$\times$ prefill and lets off-domain updates through shallow and deep
layers. Reusing layer-9's top-64 neighbor indices, softmax weights,
and $\tau=0.7$ gate across all five layers in \cref{tab:eff_gm} cuts five-layer prefill $3.7\times$
to \EffSharedFiveX{}$\times$, reaches \EffSharedFiveSignClean{} zero-overlap with 1-bit values and
\EffSharedFiveClean{} with int8 versus 2.323 for independent five-layer gating, and reduces
forgetting to \EffSharedFiveFwDiff{} on FineWeb and $+0.000$ on Code because layer 9 separates
domains most sharply. Skipping lookups on the 50\% lowest-entropy tokens keeps 89\% of the
five-layer zero-overlap gain at \EffEntSkipFiveClean{} with FineWeb within $+0.002$ nats, halving
lookup work on News and searching only 20\% of Code tokens. Combining two-branch concat-8 with
shared five-layer 1-bit gradient memory reaches \EffThreeAll{} overall and \EffThreeClean{}
zero-overlap with no forgetting at \EffThreeX{}$\times$ prefill and \EffSharedFiveFpGB{}\,GB
exact-key or \EffSharedFivePqGB{}\,GB PQ64 storage, down from \CostMorsFullX{}$\times$ and 257\,GB
uncompressed. Pairing concat-16 with shared five-layer GM reaches \EffThreeSixteenClean{}, ahead of
Full CPT at 2.256 and close to the Qwen3-4B base at 2.239.

\begin{table*}[t]
\centering\footnotesize
\setlength{\tabcolsep}{5pt}
\begin{tabular}{@{}lrrrrrr@{}}
\toprule
& \multicolumn{4}{c}{Test NLL} & \multicolumn{2}{c}{Storage} \\
\cmidrule(lr){2-5}\cmidrule(lr){6-7}
Gradient Memory Variant (Qwen3-1.7B, 20M News-2026) & All $\downarrow$ & Zero-ov.\ $\downarrow$ & FW $\downarrow$ & Code $\downarrow$ & fp16 & PQ64 \\
\midrule
\TabEffGmBody
\bottomrule
\end{tabular}
\caption{Gradient-memory compression, token subsampling, and shared layer-9 multi-layer lookup on
Qwen3-1.7B News-2026 with a $\tau=0.7$ cosine gate. All NLLs use exact fp16 keys, and PQ64 storage
is computed analytically at 64\,B/key. The step size $c$ is tuned on the News tuning half over
$\{0.05,0.1,0.15,0.2,0.3\}$, selecting $c=0.15$ for int8 layer-9. $^\dagger$Storage with 1-bit
values and one shared key index; rows above the measured 1-bit row use int8 values, and 1-bit
values across all five layers improve slightly over int8 at \EffSharedFiveSignClean{} versus
\EffSharedFiveClean{} zero-overlap.}
\label{tab:eff_gm}
\end{table*}

\subsection{Prefill Latency, Autoregressive Decode, and 100M-Token Scaling}

\paragraph{Prefill versus Decode Latency.} \Cref{tab:eff_lat} separates batch-8 prefill from
single-stream KV-cached decoding on V100. Placing gradient values in GPU memory removes the PCIe
gather overhead from host RAM, cutting decode latency from \EffDecodeHostGmMs{}\,ms/tok, or
$3.92\times$ base latency, down to \EffDecodeGpuGmMs{}\,ms/tok, which is $1.07\times$ base latency
with a 10\% GPU-resident $k=16$ store. For two-branch \method{}, batching the base and concatenated
branches at batch size 2 adds little per-token decode cost because small-batch decoding is bounded
by weight bandwidth. Concat-4 decodes at \EffDecodeConcatFourMs{}\,ms/tok, or $1.04\times$ base and
faster than Qwen3-4B at \EffDecodeFourBMs{}\,ms/tok, while concat-8 decodes at
\EffDecodeConcatEightMs{}\,ms/tok, or $1.18\times$ base and on par with Qwen3-4B, leaving the extra
work in prompt prefill.

\begin{table}[t]
\centering\scriptsize
\setlength{\tabcolsep}{2.4pt}
\begin{tabular}{@{}lrrr@{}}
\toprule
Configuration (V100 32\,GB) & Latency & vs.\ 1.7B & Note \\
\midrule
\TabEffLatBody
\bottomrule
\end{tabular}
\caption{Measured V100 wall-clock latency for batch-8 prefill over $512\times 257$ tokens and
single-stream KV-cached autoregressive decode with a 256-token prompt and 128 generated tokens.
Both batch-size-2 two-branch \method{} and GPU-resident gradient memory match or outperform plain
Qwen3-4B in decode latency.}
\label{tab:eff_lat}
\end{table}

\begin{figure}[t]
\centering
\includegraphics[width=\columnwidth]{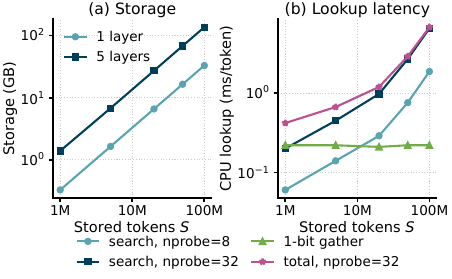}
\caption{Measured 1M--100M token scaling with 1-bit values, IVF-PQ64 keys, and one shared key index
for five layers. \textbf{(a)}~Storage. \textbf{(b)}~Per-token CPU lookup latency with 16 threads:
FAISS IVF-PQ64 search at $\text{nprobe}\in\{8,32\}$, 1-bit gather and unpack, and total latency at
$\text{nprobe}=32$.}
\label{fig:scale100m}
\end{figure}

\paragraph{Scaling to 100M Tokens.} \Cref{fig:scale100m} measures storage and 16-thread CPU lookup
latency from 1M to 100M tokens using 1-bit values, IVF-PQ64 keys, and one shared key index across
five layers. On exact 100M-token Wikipedia, layer-9 gradient memory lowers NLL from
\WikiHundredWikiBase{} to \WikiHundredWikiGm{}, a \WikiHundredWikiGmDiff{} reduction with FineWeb
shifted by \WikiHundredFwGmDiff{}, and \method{} combining 16 passages with layer-9 GM reaches
\WikiHundredWikiMors{} with FineWeb change \WikiHundredFwMorsDiff{}.

\section{Model Size Scaling and Qwen3-8B Evaluation}
\label{app:size}

This section provides the full model-size scaling table behind \cref{fig:size} and details the
gradient-memory evaluation on Qwen3-8B-Base.

\subsection{Equivalent Size Across Qwen3-0.6B to 8B}

\Cref{tab:size} lists the complete results behind \cref{fig:size}. Every model size uses the same
recipe: five \textit{o\_proj} writes at matched relative depths, layers 2/9/16/23/27 of 28 for 0.6B
and 1.7B and layers 3/12/21/30/35 of 36 for 4B, top-64 soft lookup with $\beta_{\mathrm{sm}}=0.3$,
step size $c$ tuned on the tuning half's in-domain NLL and reused inside \method{}, and the same
fixed-share prior. Builds stream the datastore in two passes, first finding exact top-$k$
neighbors per evaluation query and then running a backward pass that accumulates only the retrieved
values, matching the in-memory build on Qwen3-1.7B to $10^{-4}$ nats. Qwen3-4B runs in fp16, matching fp32 to $10^{-5}$ nats.

To anchor the upper end of the base curve without extrapolation on Wikipedia or PopQA, we evaluate
Qwen3-8B-Base, which has 6.95B non-embedding parameters, in fp32 pipelined across two V100 GPUs
without a leading end-of-text token of id 151643, since Qwen3-Base has no BOS token and leading
151643 introduces an attention-sink artifact on 8B while fp16 overflows on code. This protocol
gives monotonic 8B base scores of 2.096 on News, 1.926 on Wikipedia, 2.135 on FineWeb, 0.965 on
Code, and 45.1\% on PopQA. Equivalent size interpolates base NLL or PopQA error linearly in
$\log N$ over non-embedding parameters $N\in\{0.44, 1.4, 3.6, 6.95\}\text{B}$ and extends the final
segment beyond 8B as a conservative lower bound under convex scaling.

\begin{table*}[t]
\centering\footnotesize
\setlength{\tabcolsep}{4pt}
\begin{tabular}{@{}lrrrrrrrrrrrrr@{}}
\toprule
& \multicolumn{3}{c}{News-2026 (all)} & \multicolumn{3}{c}{News-2026 (zero-ov.)} & \multicolumn{3}{c}{Wikipedia}
& FineWeb & \multicolumn{3}{c}{PopQA (\%)} \\
\cmidrule(lr){2-4}\cmidrule(lr){5-7}\cmidrule(lr){8-10}\cmidrule(lr){12-14}
Model & base & \method{} & equiv. & base & \method{} & equiv. & base & \method{} & equiv. & $\Delta$ & base & docs & equiv. \\
\midrule
\TabSizeBody
\bottomrule
\end{tabular}
\caption{Memory versus model size across Qwen3 models, reporting test NLL in nats on 20M-token
datastores where \method{} combines the base model, 16 passages, and five-layer gradient memory.
``equiv.'': equivalent size as a multiple of non-embedding parameters, with $\geq$ denoting an
extrapolated lower bound beyond 8B. $^\dagger$fp32 Qwen3-8B-Base anchor with 6.95B non-embedding
parameters, evaluated without a leading end-of-text token. FineWeb $\Delta$ is the change under
Wikipedia \method{}; PopQA reports 10-way cloze accuracy with 16 Wikipedia passages.}
\label{tab:size}
\end{table*}

\subsection{Gradient Memory on Qwen3-8B}

\Cref{tab:eightbgm} evaluates 1-bit gradient memory on Qwen3-8B-Base over the 20M-token News-2026
datastore using the 1.7B recipe with 256-dimensional cosine keys, top-64 soft lookup, and
$\beta_{\mathrm{sm}}=0.3$. We build a single-layer store at layer 12 of 36 with $c=\EightBGmC{}$ and
a five-layer store at layers 3, 12, 21, 30, and 35 sharing the layer-12 search. Store gradients are
collected via an fp16 backward pass with loss scaling, and all scoring runs in fp32. Gradient memory alone recovers two-thirds of the 16-passage gain on zero-overlap news. Writing to
five layers instead of one raises the standalone gain from \EightBGmCleanGain{} to
\EightBGmFiveCleanGain{} nats and the total \method{} gain over base from \EightBMorsGmCleanGain{}
to \EightBMorsGmFiveCleanGain{} nats, adding 0.014 and 0.022 nats over 16-passage \method{}, matching
the five-layer pattern at 1.7B. Both the $\tau=0.7$ gate and \method{}'s online reweighting remove
the small off-domain shift on Code, whereas concatenated top-8 RAG degrades FineWeb by $+0.031$
nats.

\begin{table}[t]
\centering
\small
\setlength{\tabcolsep}{1.8pt}
\begin{tabular}{@{}lrrrr@{}}
\toprule
& \multicolumn{2}{c}{News NLL} & \multicolumn{2}{c}{$\Delta$ vs.\ base} \\
\cmidrule(lr){2-3}\cmidrule(lr){4-5}
Method & All & Zero-ov. & FineWeb & Code \\
\midrule
\TabEightBGmBody
\bottomrule
\end{tabular}
\caption{1-bit gradient memory on Qwen3-8B-Base under fp32 scoring with the 20M-token News-2026
datastore across 256 test windows and 181 zero-overlap windows. The base row reports absolute
FineWeb and Code NLL.}
\label{tab:eightbgm}
\end{table}

\section{Mechanistic Analysis: Depth, Locality, and Gradient Spectrum}
\label{app:mech}

This section provides the full supporting experiments for \cref{sec:systems}, covering write depth
and Wikipedia baselines for H1, cosine gating and hyperparameter sensitivity for H1, and gradient
spectra, PCA value compression, and the Python code datastore for H2.

\subsection{Write Depth and Wikipedia Baselines}
\label{app:gradmem}

\begin{figure*}[t]
\centering
\includegraphics[width=0.95\textwidth]{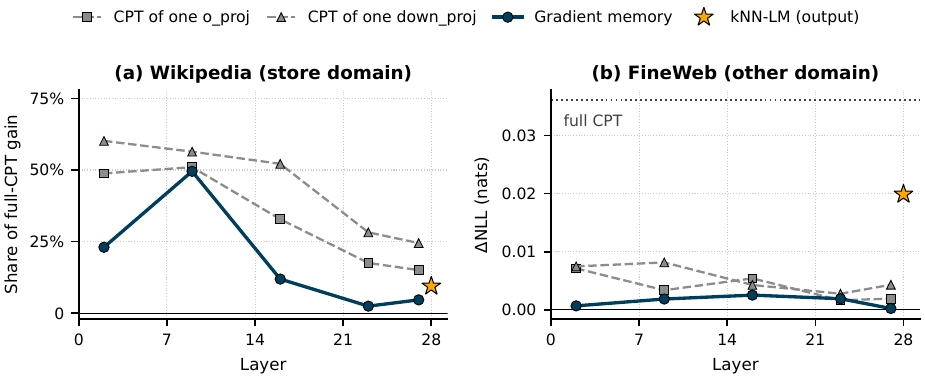}
\caption{Write depth on Qwen3-1.7B with a 20M-token Wikipedia datastore. \textbf{(a)}~Wikipedia gain
as a share of Full CPT for gradient memory, single-matrix CPT, and kNN-LM. \textbf{(b)}~FineWeb
loss change.}
\label{fig:depth}
\end{figure*}

\Cref{fig:depth} separates the effect of write location from the effect of a weight update.
The largest gains from gradient memory occur at intermediate layers, not at the output.
The depth sweep uses mean-centered keys. Elsewhere we use unit-norm keys, which improve the
layer-9 gain from 0.021 to 0.023 nats. The scales $\mathrm{rms}_{\mathrm{out}}$ and
$\mathrm{rms}_{\mathrm{grad}}$ are calibrated as medians on the tuning split.

\Cref{tab:wiki_controls} asks whether changing only the output-layer keys closes the gap.
Across the exact-search sweep we vary the key representation, distance metric, and $k$, tuning
temperature and interpolation on held-out Wikipedia windows. Last-FFN-input keys help output
kNN-LM, but moving from final to layer-9 keys does less than moving the write itself. GRACE
matches intermediate-layer gradient memory on Wikipedia at greater off-domain cost. FineWeb
replay keeps FineWeb loss close to base for both training baselines, but full CPT still
raises loss on unreplayed Python.

\begin{table}[t]
\centering\scriptsize
\setlength{\tabcolsep}{4pt}
\begin{tabular}{@{}lrrr@{}}
\toprule
Method & Wiki $\downarrow$ & FineWeb $\downarrow$ & Code $\downarrow$ \\
\midrule
Base Qwen3-1.7B & 2.231 & 2.383 & 1.158\\
\midrule
\multicolumn{4}{@{}l}{\emph{Output interpolation with tuned cosine keys}}\\
Final hidden state & 2.224 & 2.390 & 1.173\\
Last FFN input & 2.222 & 2.398 & 1.195\\
Layer-9 inputs & 2.227 & 2.394 & 1.176\\
\multicolumn{4}{@{}l}{\emph{Intermediate writes and continued pretraining}}\\
Layer-9 gradient memory & 2.211 & 2.385 & 1.158\\
GRACE, gated $M{=}256$ & 2.208 & 2.387 & 1.159\\
LoRA CPT + FineWeb replay & 2.192 & 2.380 & 1.158\\
Full CPT + FineWeb replay & 2.189 & 2.383 & 1.181\\
\bottomrule
\end{tabular}
\caption{Write-depth and baseline controls for the 20M-token Wikipedia datastore on Qwen3-1.7B.
All scores are test NLL in nats. The output controls use $k=32$ for final hidden states and
$k=1024$ for the other keys. The layer-9 memory row uses the same centered-key setting as
\cref{fig:depth}.}
\label{tab:wiki_controls}
\end{table}

\subsection{Locality Gate, Hyperparameter Sensitivity, and Step-Size Transfer}
\label{app:mech_sens}

On Qwen3-1.7B with the 20M-token Wikipedia datastore and unit-norm layer-9 keys, mean top-1 cosine
similarity separates in-domain Wikipedia queries, with mean 0.734 and median 0.728, from FineWeb at
mean 0.650 and median 0.643 and Python code at mean 0.535 and median 0.532. On 2026 news the
separation widens to 0.773 versus 0.589 on FineWeb and 0.481 on Code. On News-2026, tuning $c$ on the finer grid selects
$c=0.15$, yielding $-0.056$ zero-overlap with $\tau=0.7$, $+0.002$ on FineWeb, and $0.000$ on Code,
whereas the sweep in \cref{fig:review_summary}(b) uses $c=0.20$, where $\tau=0.7$ cuts forgetting
from $+0.040$ on Code and $+0.018$ on FineWeb to $0.000$ and $+0.003$ while keeping $-0.046$ of the
$-0.047$ zero-overlap gain.

\begin{figure*}[t]
\centering
\includegraphics[width=\textwidth]{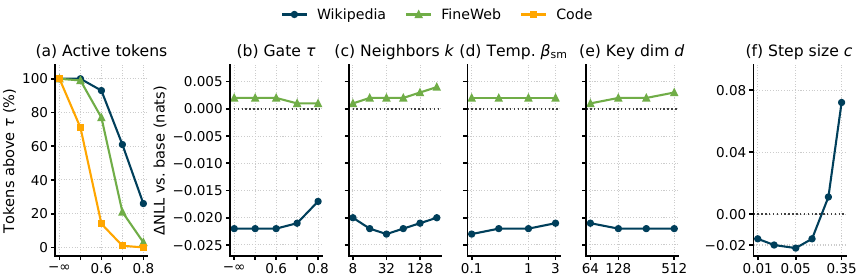}
\caption{Radius deferral and hyperparameter sensitivity of layer-9 gradient memory on Qwen3-1.7B
with the 20M-token Wikipedia datastore. \textbf{(a)}~Share of scored tokens whose best match
exceeds $\tau$. \textbf{(b)--(f)}~Test NLL change relative to base as one setting varies around
$k{=}64$, $\beta_{\mathrm{sm}}{=}0.3$, $d{=}256$, $c{=}0.05$, and no gate. Negative values denote gains
on Wikipedia and positive values denote forgetting on FineWeb; the step-size sweep scores Wikipedia
only.}
\label{fig:mechsens}
\end{figure*}

\Cref{fig:mechsens} plots sensitivity across $\tau$, $k$, $\beta_{\mathrm{sm}}$, $d$, and $c$ on
Wikipedia. FineWeb forgetting grows monotonically with $k$ toward the global-step limit, while
gating at $\tau=0.7$ keeps 96\% of the Wikipedia gain and reduces FineWeb forgetting to 0.000 nats.
Across broad ranges of $k$, $\beta_{\mathrm{sm}}$, and $d$, NLL moves by at most 0.003 nats, and
the step size $c$ has a smooth minimum near $c=0.05$. Transferring $(c,\tau)=(0.05, 0.7)$ tuned
solely on Wikipedia directly to News-2026 without retuning yields $-0.078$ nats overall and
$-0.045$ zero-overlap, with FineWeb at $+0.0002$ and Code at $0.000$. \Cref{tab:ctransfer} shows
that standalone five-layer gradient memory is sensitive to $c$ across domains, whereas \method{}
absorbs step-size mismatch and a zero-tuning multi-$c$ ladder beats every single tuned $c$.

\begin{table}[t]
\centering\scriptsize
\setlength{\tabcolsep}{2.8pt}
\begin{tabular}{@{}lrrrr@{}}
\toprule
& \multicolumn{2}{c}{News zero-ov.\ ($\Delta$)} & \multicolumn{2}{c}{Wikipedia ($\Delta$)} \\
\cmidrule(lr){2-3}\cmidrule(lr){4-5}
5-Layer GM Step Size $c$ & Alone & In \method{} & Alone & In \method{} \\
\midrule
\TabCrossDomainCBody
\bottomrule
\end{tabular}
\caption{Cross-domain step-size $c$ transfer on Qwen3-1.7B with 20M-token datastores, reporting
$\Delta$NLL relative to base. Standalone five-layer GM is sensitive to $c$, whereas \method{}
absorbs mismatch and a zero-tuning multi-$c$ ladder outperforms every single tuned $c$.}
\label{tab:ctransfer}
\end{table}

\subsection{Gradient Spectrum, PCA Compression, and Code Datastore}
\label{app:spectrum}

\begin{figure}[t]
\centering
\includegraphics[width=\columnwidth]{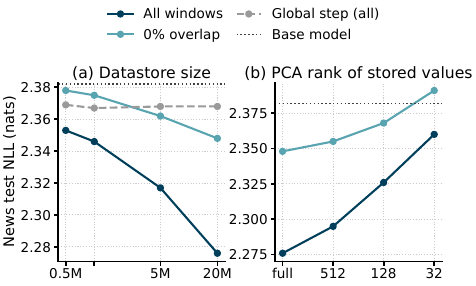}
\caption{News-2026 datastore scaling and PCA value compression of layer-9 gradients on Qwen3-1.7B,
reporting test NLL in nats. \textbf{(a)}~NLL as the datastore grows; Global is one dense gradient
step scored on all windows. \textbf{(b)}~NLL on the 20M-token store when values retain only their
top PCA components. FineWeb NLL remains within 0.014 nats of base across all settings.}
\label{fig:newsscalerank}
\end{figure}

\Cref{tab:spectral} shows why a bulk measure of gradient energy is a poor proxy for useful
retrieved directions. News has the lowest effective rank and the most energy in the leading
32 eigenvectors, but the loss reduction is least robust to projecting onto those components.
On Wikipedia, projecting onto 32 components estimated from 200k tokens retains most of the
gain while reducing total storage from 2,564 to 576 bytes per token, including the key.
\Cref{fig:newsscalerank} shows how news loss varies across store sizes and projection ranks.

\Cref{tab:gradmemcode} supplies the Python counterexample to the news locality result. A
global step lowers held-out code loss, but local gradient memory does not reliably improve
on the base model for this datastore.

\begin{table}[t]
\centering\scriptsize
\setlength{\tabcolsep}{2.5pt}
\begin{tabular}{@{}lrrrrr@{}}
\toprule
Domain (20M, L9) & RMS $\|b\|$ & $r_{\mathrm{eff}}$ & Top-32 & Top-256 & 32-PC \\
\midrule
\TabSpectralRankBody
\bottomrule
\end{tabular}
\caption{Full-datastore layer-9 output-gradient spectrum on Qwen3-1.7B with $d_{\mathrm{out}}=2048$:
RMS gradient norm, Roy--Vetterli effective rank $r_{\mathrm{eff}}=\exp(H(\tilde\sigma^2))$, energy
share in the top 32 and top 256 eigenvectors, and fraction of layer-9 loss reduction retained by
the top 32 principal components.}
\label{tab:spectral}
\end{table}

\begin{table}[t]
\centering\scriptsize
\setlength{\tabcolsep}{4pt}
\begin{tabular}{@{}lrrr@{}}
\toprule
Method (20M Code) & Code $\downarrow$ & Wiki $\downarrow$ & FW $\downarrow$ \\
\midrule
\TabGradMemCodeBody
\bottomrule
\end{tabular}
\caption{Test NLL in nats on Qwen3-1.7B with a 20M-token Python code datastore. Hyperparameters are
tuned on Code and applied unchanged to Wikipedia and FineWeb.}
\label{tab:gradmemcode}
\end{table}

\section{Cross-Domain Safety and Interaction with Continued Pretraining}
\label{app:domain}

This section evaluates worst-case safety across matched and mismatched domain--datastore pairs as
summarized in \cref{sec:use}, and examines how a datastore compares and interacts with continued
pretraining on Wikipedia, Python code, and FineWeb.

\subsection{Equal-FLOP Safety Across Nine Domain--Datastore Pairs}
\label{app:safety}

\begin{figure}[t]
\centering
\includegraphics[width=\columnwidth]{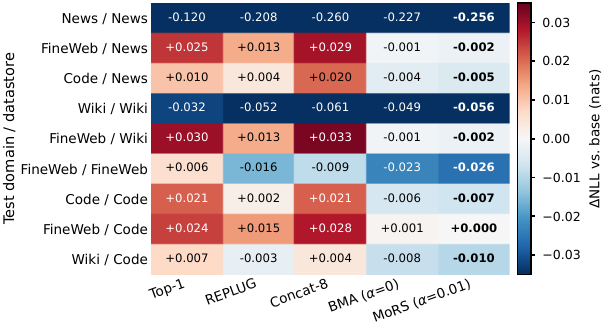}
\caption{Equal-FLOP document strategies across all nine matched and mismatched domain--datastore
pairs on Qwen3-1.7B reading the same 16 MiniLM passages. Each cell reports test NLL change relative
to base, with blue indicating improvement and red degradation. Top-1 degrades 7 of 9 slices, REPLUG
5, Concat-8 6, and fixed-share \method{} none.}
\label{fig:equalflop}
\end{figure}

\Cref{fig:equalflop} compares top-1 RALM, REPLUG~\citep{shi2024replug}, concatenated top-8,
Bayesian model averaging with $\alpha=0$, and fixed-share \method{} with $\alpha=0.01$ over the
same 16 MiniLM passages across News-2026, Wikipedia, FineWeb, and Code. Static ensembling and
prompt concatenation degrade mismatched slices consistently, whereas \method{} keeps every slice at or
below base loss and BMA stays within 0.001 nats of it.

\subsection{Datastore versus Continued Pretraining on Wikipedia and Code}

Given $S$ tokens of new in-domain text, we compare continued pretraining against indexing the
same text as a datastore on Qwen3-1.7B-Base using held-out Wikipedia articles and deduplicated
Python files from codeparrot-clean at $S\in\{20\text{M}, 100\text{M}\}$ tokens, where the 20M split
is a prefix of the 100M split. CPT makes one pass over 2048-token sequences with batch size 128 and
learning rate $3\times 10^{-5}$ with cosine decay to 10\%. The datastore serves 16 dense-retrieved
passages and an exact kNN-LM inside \method{}. We also pair the 20M datastores with the 1B-token
FineWeb CPT model of \cref{app:post}. Costs are V100 GPU-hours: CPT training at 7.0k tokens/s on
four GPUs, or 23 hours on eight GPUs for 1B FineWeb CPT, against one forward pass for kNN keys plus
document embeddings for the datastore.

\begin{table*}[t]
\centering\footnotesize
\begin{tabular}{@{}lllrrrr@{}}
\toprule
Domain & $S$ & Adaptation & Own domain $\downarrow$ & Other domain $\downarrow$ & FineWeb $\downarrow$ & GPU-hours \\
\midrule
\TabDomainBody
\bottomrule
\end{tabular}
\caption{Domain adaptation of Qwen3-1.7B with $S$ tokens of new Wikipedia or Python code text: test
NLL in nats on the target domain, the other domain, and FineWeb, alongside offline adaptation
compute in V100 GPU-hours.}
\label{tab:domain}
\end{table*}

\paragraph{In-Domain Gain and Build Cost.} In \cref{tab:domain}, on Wikipedia the datastore gains
0.034 and 0.063 nats at 20M and 100M tokens compared with 0.042 and 0.061 for CPT, and on Python
code it gains 0.007 and 0.034 nats compared with \DomainCodeCptSmall{} and \DomainCodeCptLarge{}
for CPT. Datastore construction requires 0.5 and 2.7 GPU-hours versus 3.1--3.2 and 15.8 for CPT,
shifting compute from offline building to per-query serving as discussed in \cref{sec:cost}.

\paragraph{Retention and Stacking.} CPT increases loss on the other two domains by
\DomainForgetMin{}--\DomainForgetMax{} nats, whereas the datastore shifts them by at most 0.005
nats, well inside the fixed-share bound of \cref{sec:method}. Combining CPT with the datastore yields
larger in-domain gains on Wikipedia, 0.052 and 0.094 nats, and 0.037 nats on 100M code.

\paragraph{Repairing General-CPT Forgetting.} After CPT on 1B FineWeb tokens, the model degrades by
0.165 nats on Wikipedia and 0.172 on code. Attaching the 20M Wikipedia datastore recovers 80\% of
the Wikipedia loss to $+0.033$, and the 20M code datastore recovers 38\% of the code loss to
$+0.107$. Part of this recovery reflects general calibration instead of domain-specific facts, as
the code datastore also lowers Wikipedia loss on this checkpoint by 0.06 nats.

\subsection{Datastore Utility After Continued Pretraining on Its Text}
\label{app:cpt}

To test whether a datastore remains useful after the model trains on its text, we compare released
Qwen3-1.7B-Base with the 1B-token FineWeb CPT model of \cref{app:post}, whose training corpus
contains the 20M--400M FineWeb datastores. Both checkpoints are evaluated with \method{} on FineWeb
and Wikipedia test windows, PopQA, and the zero-shot and fine-tuned downstream tasks of
\cref{sec:tasks} using 20M-token FineWeb and Wikipedia datastores, with results reported in
\cref{tab:cpt}.

\begin{table}[t]
\centering\scriptsize
\setlength{\tabcolsep}{4pt}
\begin{tabular}{@{}llrr@{}}
\toprule
Metric & Setting & Base & CPT \\
\midrule
\TabCptBody
\bottomrule
\end{tabular}
\caption{Qwen3-1.7B as released, denoted Base, and after CPT on 1B FineWeb tokens containing the
FineWeb datastores. Val NLL covers 256 validation windows; FineWeb and Wikipedia NLL report
test-half NLL with \method{}; PopQA and task groups report accuracy in percent, where Knowledge
averages ARC-Easy~\citep{clark2018arc}, SciQ~\citep{welbl2017sciq}, and
OpenBookQA~\citep{mihaylov2018openbookqa}, and Commonsense averages
HellaSwag~\citep{zellers2019hellaswag}, PIQA~\citep{bisk2020piqa}, and
WinoGrande~\citep{sakaguchi2020winogrande}.}
\label{tab:cpt}
\end{table}

\paragraph{Partial Absorption of Language-Modeling Gain.} CPT lowers FineWeb NLL by 0.036 nats while
raising validation Wikipedia and code NLL by 0.17 and 0.21 nats. On FineWeb, the gain of the FineWeb
datastore falls by roughly 40\% at both 20M and 100M tokens, from \CptFwGainBase{} to
\CptFwGainCpt{} nats, because text already trained into the weights offers less new signal when
re-indexed.

\paragraph{Task Gains.} On the released base model, \method{} with the 20M FineWeb datastore adds
\CptKnowBase{} points on knowledge tasks, 1.2 points on commonsense, and 1.5 points on PopQA, while
the Wikipedia datastore adds 4.1 points on PopQA. After 1B-token FineWeb CPT, these gains fall to
\CptKnowCpt{}, 0.3, 0.6, and 1.1 points, while CPT itself changes knowledge and PopQA accuracy by
only 0.1 points each. After task fine-tuning, neither checkpoint changes by more than 0.3 points
with retrieval.

\section{Downstream Tasks and Post-Training Evaluation}
\label{app:tasks_all}

This section reports the downstream evaluations supporting H3 from \cref{sec:tasks}, covering
zero-shot benchmarks, post-cutoff News-2026 Event QA under varying retrieval strength, and
instruction and reasoning post-training.

\subsection{Zero-Shot Benchmarks and News-2026 Event QA}
\label{app:tasks}

\paragraph{Zero-Shot Benchmarks.} \Cref{tab:gradmemtasks} evaluates each method zero-shot with
hyperparameters frozen from language modeling. PopQA measures long-tail factual recall, the
knowledge group tests science facts, the commonsense group tests physical and social plausibility,
and LAMBADA tests discourse-based final-word prediction. Gains concentrate on PopQA and knowledge,
whereas commonsense moves by at most 1.2 points and \method{} and gradient memory change LAMBADA
by at most 0.02 nats.

\begin{table}[t]
\centering\scriptsize
\setlength{\tabcolsep}{3.5pt}
\begin{tabular}{@{}lrrrr@{}}
\toprule
Method (no task tuning) & PopQA $\uparrow$ & Know. $\uparrow$ & CS $\uparrow$ & LAMB. $\downarrow$ \\
\midrule
\TabGradMemTasksBody
\bottomrule
\end{tabular}
\caption{Zero-shot downstream tasks on Qwen3-1.7B with 20M-token datastores, reporting accuracy in
percent where higher is better and LAMBADA NLL where lower is better. Know.: ARC-Easy, SciQ,
OpenBookQA; CS: HellaSwag, PIQA, WinoGrande. Bold marks the best score per block.}
\label{tab:gradmemtasks}
\end{table}

\begin{table}[!t]
\centering\scriptsize
\setlength{\tabcolsep}{2.2pt}
\begin{tabular}{@{}lrrrrrr@{}}
\toprule
& \multicolumn{4}{c}{10-way accuracy} & \multicolumn{2}{c}{3-shot gen.} \\
\cmidrule(lr){2-5}\cmidrule(lr){6-7}
Method (Qwen3-1.7B) & All & In & Out & Hard & EM & F1 \\
\midrule
\TabNewsQaBody
\bottomrule
\end{tabular}
\caption{Post-cutoff 2026 News Event QA on ContinuousBench/News-2026-09 across $N{=}\NewsQaN{}$
questions, reported as accuracy in percent. In/Out split the \NewsQaNIn{} questions with and
\the\numexpr\NewsQaN-\NewsQaNIn\relax{} without a supporting article in the 20M-token datastore.
Hard uses 9 type-matched MiniLM distractors. Right: 3-shot greedy generation EM and token F1. All
hyperparameters are frozen from LM evaluation.}
\label{tab:newsqa}
\end{table}

\paragraph{Post-Cutoff News-2026 Event QA.} To evaluate downstream factual QA on events written
after pretraining, we score the official QA split of
ContinuousBench/News-2026-09~\citep{liu2026continuousbench} containing \NewsQaN{} short-answer
questions, summarized in \cref{tab:newsqa}. A question is marked in-store when at least one
supporting article appears among the 29,040 articles of our 20M-token datastore, which accounts for
\NewsQaNIn{} questions. We evaluate 10-way forced choice by summed answer log-probability under two
distractor sets: random answers from other 2026 questions with seed~0, and hard distractors formed
by the 9 MiniLM-nearest answers matching the gold answer's category among number, date, single-word
entity, multi-word entity, or other while neither equaling nor containing the gold answer.
Length-normalized per-token scoring preserves the lead of \method{} over Full CPT with replay,
\NewsQaMorsDocssixteenMean{}\% against \NewsQaFullCptReplayfiftyMean{}\%, with \method{}, \method{} with
gradient memory, and REPLUG within 0.2 points of each other.
We also evaluate 3-shot greedy generation by normalized exact match and token F1, decoding the
argmax of the mixture distribution until newline mass exceeds every other token. All methods reuse
the 20M-token News-2026 datastore, MiniLM retriever, and LM-calibrated hyperparameters without QA
tuning.

Most of the gain appears on in-store questions. Passage-backed \method{} raises in-store accuracy by
\NewsQaMorsDocssixteenDiffIn{} points, from \NewsQaBaseIn{}\% to \NewsQaMorsDocssixteenIn{}\%, and
out-of-store accuracy from \NewsQaBaseOut{}\% to \NewsQaMorsDocssixteenOut{}\%, compared with
\NewsQaFullCptReplayfiftyIn{}\% and \NewsQaFullCptReplayfiftyOut{}\% for Full CPT with 50\% FineWeb
replay. Overall, \method{} surpasses Full CPT with replay by 6.6 points on random distractors and
14.6 points on hard distractors, and beats REPLUG by 0.7 points. Prompt-free GM 5L improves over
base by \NewsQaGmFivelDiff{} points overall, \NewsQaGmFivelDiffIn{} in-store, and 3.3 points on hard
distractors, matching LoRA CPT with replay. Adding GM to 16-passage \method{} shifts accuracy by at
most 0.5 points. In 3-shot generation, \method{} reaches \NewsQaMorsDocssixteenEm{}\% EM and
\NewsQaMorsDocssixteenFone{}\% F1, close to concat-8 RAG at \NewsQaConcateightRagEm{}\% EM and
\NewsQaConcateightRagFone{}\% F1 and well above Full CPT with replay at
\NewsQaFullCptReplayfiftyEm{}\% EM and \NewsQaFullCptReplayfiftyFone{}\% F1, while live GM L9 raises
F1 over base by 1.3 points.

\paragraph{Gradient Memory under Weak Retrieval at 1.7B and 8B.}
\Cref{tab:gmweakret} varies the passages supplied to \method{} across five regimes: MiniLM top-16; a
gold-free set formed by removing every passage containing the gold answer from the MiniLM top-64
and keeping the first 16; 16 random datastore windows; the MiniLM top-1 passage truncated to 32
tokens; and no passages. GM 5L runs on the question and answer tokens as an additional mixture
source. On Qwen3-8B-Base, GM 5L uses the five-layer 1-bit store of \cref{tab:eightbgm} with shared
layer-12 search, values at layers 3, 12, 21, 30, and 35, $c=0.05$, and $\tau=0.7$, evaluated
without a leading end-of-text token. On 8B, GM 5L adds $\GmWeakEightBNoneGain{}$,
$\GmWeakEightBRandGain{}$, $\GmWeakEightBBudgetGain{}$, and $\GmWeakEightBMissGain{}$ points
without passages, with random passages, with the 32-token passage, and with gold-free passages, and
$\GmWeakEightBMinilmGain{}$ points with MiniLM passages. In 3-shot generation on 8B, GM 5L raises
in-store EM by 0.5 to 2.2 points across all conditions, from 3.2\% to 5.5\% without passages and
from 48.6\% to 50.9\% with MiniLM passages.

\subsection{Reasoning and Instruction Following After Post-Training}
\label{app:post}

To test retrieval on reasoning and instruction following after post-training, we fine-tune
Qwen3-1.7B-Base, both as released and after 1B-token FineWeb-Edu CPT, on 40k
MetaMathQA~\citep{yu2024metamath} and 40k Tulu-3 SFT~\citep{lambert2024tulu3} conversations for one
epoch at learning rate $2\times 10^{-5}$ with loss on assistant tokens. Each model is fine-tuned
without documents or with one of the top four retrieved documents prepended to the first user
turn of half the training examples. Math examples retrieve from a 47M-token math datastore
of 195k MetaMathQA items from the disjoint question half, while other examples retrieve from the 400M-token FineWeb datastore; items
sharing a 13-gram with GSM8K test or IFEval are removed from both. We evaluate greedy exact-match
accuracy on GSM8K~\citep{cobbe2021gsm8k} and prompt-level strict accuracy on
IFEval~\citep{zhou2023ifeval} alone, with the top document, and with \method{} over the model alone
and 16 documents with prior $1/2$ on the model alone. Mixture weights update on the user turn and
then on each generated token decoded as the mixture argmax.

\begin{table*}[t]
\centering\footnotesize
\begin{tabular}{@{}llrrrrrrrr@{}}
\toprule
& & \multicolumn{5}{c}{GSM8K accuracy (\%)} & \multicolumn{3}{c}{IFEval strict (\%)} \\
\cmidrule(lr){3-7}\cmidrule(l){8-10}
& & & \multicolumn{2}{c}{Math store} & \multicolumn{2}{c}{FineWeb store} & & \multicolumn{2}{c}{FineWeb store} \\
\cmidrule(lr){4-5}\cmidrule(lr){6-7}\cmidrule(l){9-10}
Model & Docs in SFT & Alone & top-1 & \method{} & top-1 & \method{} & Alone & top-1 & \method{} \\
\midrule
\TabPostBody
\bottomrule
\end{tabular}

\vspace{8pt}
\setlength{\tabcolsep}{8.5pt}
\begin{tabular}{@{}llrrrrrr@{}}
\toprule
& & \multicolumn{3}{c}{MetaMathQA NLL (math store)} & \multicolumn{3}{c}{Tulu-3 NLL (FineWeb store)} \\
\cmidrule(lr){3-5}\cmidrule(l){6-8}
Model & Docs in SFT & Alone & top-1 & \method{} & Alone & top-1 & \method{} \\
\midrule
\TabPostNllBody
\bottomrule
\end{tabular}
\caption{Post-training evaluation with Qwen3-1.7B. Top: exact-match GSM8K and strict prompt-level
IFEval accuracy in percent over all 1,319 GSM8K and 541 IFEval items. Bottom: held-out response NLL
in nats per token on 500 MetaMathQA and 486 Tulu-3 items.}
\label{tab:post}
\end{table*}

\paragraph{Reasoning and Instruction Following.} Across all post-trained checkpoints in
\cref{tab:post}, retrieval does not improve GSM8K or IFEval. Models fine-tuned with retrieved
worked solutions gain at most 0.3 points on GSM8K and stay within 0.001 nats in held-out response
NLL, while models fine-tuned without documents drop by 3--5 points. Retrieving from FineWeb lowers
GSM8K accuracy by 7.6--10.1 points for document-trained models and 29--37 points for the others,
whose outputs hit the length limit on up to 37\% of questions. On IFEval, retrieval changes accuracy by
at most $+0.9$ points and lowers the CPT model fine-tuned without documents by 4.2 points. CPT before SFT
changes standalone accuracy by at most 0.6 points.

\paragraph{Local Gradient Updates on GSM8K.} On the untuned base model at 59.7\% zero-shot greedy
GSM8K accuracy, per-query test-time training updates a rank-16 adapter across every linear layer
with AdamW on the eight retrieved math-store solutions and resets after each question. Across the
first 160 test questions, one step shifts accuracy by $+1.9$ points and three steps by $+7.5$
points, where a single question corresponds to 0.6 points. By comparison, prepending a single
retrieved solution in context raises base accuracy by 11.8 points to 71.5\% across all 1,319
questions, while a random non-neighbor solution from the same store drops 1.7 points to 58.0\%,
leaving a 13.5-point gap. A retrieved solution thus acts as an in-context demonstration for the
untuned base model, which still trails the 75.7\% post-trained model, but stops helping after post-training.

\paragraph{Free Generation and the Regret Guarantee.} Under teacher-forced scoring on held-out
responses, where ground-truth tokens are observed, \method{} stays within 0.009 nats of the base
model. During free generation, no ground-truth continuation is available. Any prepended document
makes the user prompt slightly more predictable, which leaves under 5\% weight on the standalone
branch for models fine-tuned without documents, and subsequent updates on the mixture's own
generated tokens reinforce those weights. Under FineWeb retrieval, these models lose 28.7--29.8
points with top-1 and 32.5--37.4 points with \method{}, so extending the guarantee to free
generation requires an external signal such as answer verification.

\section{Reproducibility and Artifacts}
\label{app:repro}

We summarize the models, datasets, licenses, split counts, hardware, compute, tuning grids, and
software versions used in this work. No human annotators or human-subject studies were involved.
The generated table sources retain the full sweeps for test-time training, output kNN-LM
settings, retrieval backends, and gradient compression summarized in the text.

\subsection{Models, Datasets, and Statistics}

\paragraph{Models and Parameter Counts.} \Cref{tab:models} lists the Hugging Face identifiers,
total and non-embedding parameter counts, layer counts, and licenses for every pretrained model and
dense retriever in the paper. All checkpoints are public open-weight releases evaluated for
academic research under their stated licenses.

\begin{table*}[t]
\centering\footnotesize
\setlength{\tabcolsep}{7pt}
\begin{tabular}{@{}llrrrl@{}}
\toprule
Role & Hugging Face Identifier & Total & Non-emb. & Layers & License \\
\midrule
Primary LM & \texttt{Qwen/Qwen3-1.7B-Base} & 1.72B & 1.41B & 28 & Apache-2.0 \\
Scaling LM & \texttt{Qwen/Qwen3-0.6B-Base} & 596M & 440M & 28 & Apache-2.0 \\
Scaling LM & \texttt{Qwen/Qwen3-4B-Base} & 4.02B & 3.63B & 36 & Apache-2.0 \\
Scaling anchor & \texttt{Qwen/Qwen3-8B-Base} & 8.19B & 6.95B & 36 & Apache-2.0 \\
Replication LM & \texttt{openai-community/gpt2-large} & 774M & 708M & 36 & Modified MIT \\
Dense retriever & \texttt{sentence-transformers/all-MiniLM-L6-v2} & 22.7M & 10.8M & 6 & Apache-2.0 \\
\bottomrule
\end{tabular}
\caption{Pretrained models and dense retriever used across all experiments, reporting exact Hugging
Face identifiers, total and non-embedding parameter counts, transformer layer counts, and upstream
licenses.}
\label{tab:models}
\end{table*}

\begin{table*}[t]
\centering\scriptsize
\setlength{\tabcolsep}{4pt}
\begin{tabular}{@{}lllll@{}}
\toprule
Dataset & Hugging Face Identifier & Config & Domain and Language & License \\
\midrule
News-2026-09~\citep{liu2026continuousbench} & \texttt{ContinuousBench/News-2026-09} & \texttt{corpus\_small}, \texttt{qa} & English news & Apache-2.0 \\
Wikipedia & \texttt{wikimedia/wikipedia} & \texttt{20231101.en} & English encyclopedia & CC BY-SA 3.0, GFDL \\
FineWeb-Edu~\citep{penedo2024fineweb} & \texttt{HuggingFaceFW/fineweb-edu} & \texttt{sample-10BT} & English web & ODC-By \\
CodeParrot~\citep{tunstall2022natural} & \texttt{codeparrot/codeparrot-clean} & \texttt{default} & Python code & Source repos \\
PopQA~\citep{mallen2023popqa} & \texttt{akariasai/PopQA} & \texttt{default} & English factual QA & MIT \\
ARC-Easy~\citep{clark2018arc} & \texttt{allenai/ai2\_arc} & \texttt{ARC-Easy} & English science & CC BY-SA 4.0 \\
SciQ~\citep{welbl2017sciq} & \texttt{allenai/sciq} & \texttt{default} & English science & CC BY-NC 3.0 \\
OpenBookQA~\citep{mihaylov2018openbookqa} & \texttt{allenai/openbookqa} & \texttt{main} & English science & Apache-2.0 \\
HellaSwag~\citep{zellers2019hellaswag} & \texttt{Rowan/hellaswag} & \texttt{default} & English commonsense & Public research \\
PIQA~\citep{bisk2020piqa} & \texttt{ybisk/piqa} & \texttt{default} & English commonsense & Public research \\
WinoGrande~\citep{sakaguchi2020winogrande} & \texttt{allenai/winogrande} & \texttt{winogrande\_xl} & English commonsense & Apache-2.0 \\
LAMBADA~\citep{paperno2016lambada} & \texttt{EleutherAI/lambada\_openai} & \texttt{default} & English discourse & MIT \\
MetaMathQA~\citep{yu2024metamath} & \texttt{meta-math/MetaMathQA} & \texttt{default} & English math & MIT \\
Tulu-3 SFT~\citep{lambert2024tulu3} & \texttt{allenai/tulu-3-sft-mixture} & \texttt{default} & English-led SFT & ODC-By 1.0 \\
GSM8K~\citep{cobbe2021gsm8k} & \texttt{openai/gsm8k} & \texttt{main} & English math & MIT \\
IFEval~\citep{zhou2023ifeval} & \texttt{google/IFEval} & \texttt{default} & English instructions & Apache-2.0 \\
\bottomrule
\end{tabular}
\caption{Corpora and evaluation benchmarks used across all experiments. Validation Python files use
\texttt{codeparrot/codeparrot-clean-valid}; HellaSwag and PIQA carry no explicit SPDX tag on their
upstream cards and are distributed for public academic research; Tulu-3 SFT is predominantly English
with minor multilingual and non-commercial subsets.}
\label{tab:datasets}
\end{table*}

\paragraph{Datasets, Licenses, and Intended Use.} \Cref{tab:datasets} lists each corpus and
benchmark with its Hugging Face identifier, config, language, and license. All natural-language
splits are English except for minor multilingual subsets in Tulu-3 SFT, and none of the upstream
datasets provides author demographic metadata. All evaluation is non-commercial academic research,
respecting the non-commercial terms on SciQ and Tulu-3 subsets. We will release our evaluation
code, News-2026-09 token-id scripts, and table-rebuilding commands under the MIT license for
research and reproducibility; production use would still require datastore curation and access
controls.

\paragraph{PII, Decontamination, and Data Handling.} We collect no new user data. Public news,
encyclopedia, web, and code corpora name public figures and may contain residual personally
identifying information, bias, or offensive text from their upstream sources, and we apply no extra
automated PII redaction or toxicity filtering beyond upstream curation. For News-2026-09, our
release provides token-id indexing scripts with no raw article text. In post-training, we remove
any item sharing a 13-gram with GSM8K test or IFEval prompts from both the MetaMathQA and FineWeb
datastores.

\paragraph{Corpus and Benchmark Split Sizes.} Under Qwen3 tokenization, News-2026-09 has 20.0M
datastore tokens across 29,040 articles and 5.0M validation tokens across 7,085 articles. Wikipedia
uses 20.0M and 100.0M datastore prefixes across 18,610 and 97,760 articles with 5.2M validation
tokens across 3,000 articles, and FineWeb-Edu uses 397.6M datastore tokens across 387,168
documents, a 1.0B-token CPT split across 973,086 documents, and 4.3M validation tokens across 4,000
documents. Python code uses 20.0M and 100.0M prefixes across 8,312 and 40,844 files with 6.9M
validation tokens across 3,000 files, and the decontaminated MetaMathQA datastore holds 46.8M
tokens across 195,220 items from the disjoint question half. Each language-modeling domain scores
the last 193 tokens of 512 held-out 257-token windows, split evenly into 256 tuning and 256 test
windows, with 181 zero-overlap News-2026 test windows on Qwen3 and 182 on GPT-2 Large. Downstream
evaluation covers 4,000 PopQA 10-way cloze items, 1,000 official News-2026 Event QA test questions
with 403 backed by the 20M datastore, 2,000 ARC-Easy, 500 OpenBookQA, 1,000 SciQ, 2,000 HellaSwag,
1,838 PIQA, 1,267 WinoGrande, and 2,000 LAMBADA items. Post-training uses 40,000 MetaMathQA and
40,000 Tulu-3 SFT conversations, evaluates all 1,319 GSM8K and 541 IFEval prompts, and computes
held-out response NLL on 500 MetaMathQA and 486 Tulu-3 items.

\subsection{Compute, Hyperparameters, and Software}

\paragraph{Main comparison settings.} GM 5L writes to the attention output projection at layers
2, 9, 16, 23, and 27 on Qwen3-1.7B and at layers 4, 12, 20, 28, and 35 on GPT-2 Large.
Gradient memory uses exact search unless noted. Passage methods retrieve 256-token passages
from a 64-token prefix. The primary output kNN-LM uses $\lambda=0.10$; the cosine FFN-input
variant uses $k=1024$. Concatenated RAG uses eight passages, and static REPLUG and Bayesian
model averaging use sixteen. In the replay baselines, half of each training batch is FineWeb-Edu.
The main local editing baselines use three LoRA steps for test-time training and 256 entries
with $\tau=0.7$ for GRACE.

\paragraph{Hardware and Computational Budget.} All GPU jobs ran on NVIDIA Tesla V100-PCIE-32GB
GPUs, using 1 to 8 GPUs per job on dual-socket Intel Xeon Silver 4114 hosts with 40 logical CPU
cores; 100M-token CPU retrieval benchmarks used 16 threads. Per-run build and training times are
given in \cref{tab:cost} and \cref{tab:domain}, from 0.5 GPU-hours for a 20M-token passage and kNN
index up to 185.8 GPU-hours for 1B-token FineWeb CPT. Across logged Slurm jobs, the reported Qwen3 and GPT-2 experiments and ablations used roughly 1,200
V100 GPU-hours, and total compute with exploratory runs was roughly 1,800 GPU-hours.

\paragraph{Hyperparameter Search and Best Values.} Retrieval and gradient-memory hyperparameters
are selected by minimizing NLL on the 256-window in-domain tuning split and applied unchanged to
the 256 test windows, FineWeb, Code, and downstream tasks. For gradient memory, we sweep step size
$c \in \{0.02, 0.05, 0.1, 0.15, 0.2, 0.3, 0.5\}$ and cosine gate $\tau \in \{0.6, 0.7, 0.8\}$,
with sensitivity checks over $k$, $\beta_{\mathrm{sm}}$, and $d$ in \cref{fig:mechsens}. Default
settings are $k=64$, $\beta_{\mathrm{sm}}=0.3$, $d=256$, and $\tau=0.7$, picking layer-9 $c=0.15$
on News-2026 and $c=0.05$ on Wikipedia, five-layer $c=0.05$ on News-2026, and Qwen3-8B layer-12
$c=\EightBGmC{}$. \method{} fixes $\alpha=0.01$ with equal prior mass per active source family, or
$1/2$ on the base model in compact pools and post-training. Parametric sweeps in
\cref{tab:news_controls} cover Full CPT learning rates from $3\times 10^{-6}$ to $10^{-4}$, 1 to 3
epochs, and LoRA ranks $r\in\{16, 64\}$ at $10^{-4}$ and $3\times 10^{-4}$, with one-epoch Full
CPT at $3\times 10^{-5}$ and LoRA $r=16$ at $10^{-4}$ as our primary baselines. Post-training SFT
runs one epoch at learning rate $2\times 10^{-5}$ with global batch size 64.

\paragraph{Seeds and Statistical Reporting.} On News-2026, Full CPT and LoRA CPT report 3-seed
means and standard deviations in \cref{tab:news_controls}, where zero-overlap standard deviation is
at most \FullCptSeedCleanSd{} nats. Layer-9 and five-layer gradient memory are verified over
\GmSeedN{} random key-projection seeds, with zero-overlap standard deviation at most
\SeedGmNineCleanSd{} nats. Frozen-model passage retrieval and greedy generation on News-2026 Event
QA, GSM8K, and IFEval are deterministic for a fixed datastore and retriever; remaining ablations
and cross-domain sweeps report single runs. Resampling test windows shifts NLL by at most 0.002 nats.

\paragraph{Software Packages and Metrics.} All code runs on Python 3.11.13 with PyTorch 2.5.1 under
BSD-3-Clause~\citep{paszke2019pytorch}, Hugging Face Transformers 4.57.6~\citep{wolf2020transformers}
and Datasets 4.8.5~\citep{lhoest2021datasets} under Apache-2.0, FAISS 1.15.1 on CPU and 1.14.1 on
GPU under MIT~\citep{johnson2019faiss}, NumPy 2.4.6, SciPy 1.17.1, scikit-learn 1.9.1, and tiktoken
0.14.0. Dense retrieval loads the MiniLM encoder of \cref{tab:models} directly in Transformers with
mean pooling and unit normalization. Zero-shot multiple-choice formatting and IFEval strict
prompt-level scoring use Language Model Evaluation Harness version 0.4.8~\citep{gao2024harness};
GSM8K uses deterministic greedy decoding with numeric exact match, and 3-shot News-2026 Event QA
reports normalized exact match and token F1.

\end{document}